\documentclass[11pt,a4paper]{article}

\usepackage[margin=25mm]{geometry}
\usepackage[T1]{fontenc}
\usepackage{tgtermes}
\usepackage{amsmath,amssymb,amsthm,mathtools,bm}
\usepackage{microtype}
\usepackage[authoryear,round]{natbib}
\setcitestyle{citesep={;},aysep={,},yysep={;}}
\usepackage{algorithm,algpseudocode}
\usepackage{graphicx,booktabs,makecell}
\usepackage{caption,subcaption}
\usepackage{placeins}
\usepackage[hidelinks]{hyperref}
\hypersetup{
    pdftitle={Denoising L\'evy Scores for Generative Modeling},
    pdfauthor={Chengyu Liu, Zheyuan Lai, Yuanfei Huang, Xiang Zhou}
}

\graphicspath{{figures/}}
\newcommand{\R}{\mathbb{R}}
\newcommand{\E}{\mathbb{E}}

\newcommand{\N}{\mathcal{N}}
\newcommand{\cL}{\mathcal{L}}
\newcommand{\cA}{\mathcal{A}}

\newcommand{\dd}{\mathrm{d}}
\newcommand{\eps}{\varepsilon}

\newtheorem{theorem}{Theorem}[section]

\title{\bfseries Denoising L\'evy Scores for Generative Modeling}
\author{%
    Chengyu Liu\textsuperscript{1}\quad
    Zheyuan Lai\textsuperscript{2}\quad
    Yuanfei Huang\textsuperscript{3}\quad
    Xiang Zhou\textsuperscript{1}\\[6pt]
    \normalsize\textsuperscript{1}City University of Hong Kong\qquad
    \normalsize\textsuperscript{2}National University of Singapore\\
    \normalsize\textsuperscript{3}Asia Pacific Center for Theoretical Physics}
\date{}

\begin{document}
\maketitle

\begin{abstract}
We introduce the \emph{Gaussian--L\'evy Score Model} (GLSM), a framework for L\'evy-driven sampling in score-based generative modeling under a fixed function-evaluation budget.
L\'evy jumps enable long-range transitions between separated regions, offering an alternative to Brownian Langevin relaxation
at each noise level.
Unlike existing L\'evy-based generative models, which introduce jumps through non-Gaussian forward noising, we retain Gaussian perturbations and introduce \emph{L\'evy Langevin correctors} (LLCs) only at sampling step.
These correctors depend only on the L\'evy score, a nonlocal analogue of the Stein score.
We develop \emph{denoising L\'evy score matching} (DLSM) by perturbing
the data with different levels of Gaussian noise and jointly estimating
the corresponding L\'evy scores.
On synthetic multimodal and heavy-tailed target distributions, our method
achieves up to a $9.4\times$ reduction in $W_1$ error
relative to Brownian samplers at matched NFEs.
At matched low-NFE budgets, our method achieves lower FID than Brownian
samplers on CIFAR-10, CelebA-64, and CIFAR-10-LT; on CIFAR-10-LT, it also
reproduces the long-tailed class distribution more accurately.
\end{abstract}

\section{Introduction}
\label{sec:intro}

Score-based diffusion models have become a leading approach to generative modeling, with strong performance across images, audio, and other high-dimensional domains~\citep{song2019generative,ho2020ddpm,song2021score}. They gradually perturb the data distribution toward a simple reference distribution, estimate the Stein scores of the resulting noisy marginals, and generate samples by reversing this process. Gaussian noising makes the main ingredients particularly simple: the transition density is available in closed form, denoising score matching reduces score estimation to regression with an explicit conditional target, and sufficiently strong noising provides a simple Gaussian initialization for generation~\citep{vincent2011connection,song2019generative,song2021score}.

Despite these advantages, high-quality generation often requires many sequential evaluations of the score network~\citep{song2021ddim,lu2022dpmsolver,karras2022edm}.
Much of the fast-sampling literature keeps the forward probability path fixed and changes the dynamics used for generation.
For a fixed diffusion path, the reverse-time SDE, probability-flow ODE, and more general Markov processes can realize the same marginal distributions~\citep{song2021score,holderrieth2025generator}.
This freedom can be exploited at finite sampling budgets: DDIM varies the stochasticity used for generation, while higher-order solvers and improved discretizations reduce the number of function evaluations required by the chosen dynamics~\citep{song2021ddim,lu2022dpmsolver,karras2022edm}. Even when the continuous-time marginals agree, score error and discretization can lead to substantially different finite-step behavior~\citep{cao2023exploring}.

Most of fast finite-step solvers do not, however, change the local structure of the standard Gaussian diffusion dynamics. The learned Stein score $S[p_t](x)=\nabla_x\log p_t(x)$ is a local differential quantity, and the commonly used Brownian and deterministic trajectories are continuous; neither provides a direct long-range move between separated regions of the state space. Conventional diffusion models have also been observed to lose fidelity and diversity on imbalanced data, including mode-collapse behavior~\citep{deasy2022heavy,yoon2023lim,shariatian2025dlpm}. L\'evy-driven Langevin samplers  instead use discontinuous, heavy-tailed jumps to move across low-density regions, and have demonstrated improved exploration of multimodal targets~\citep{simsekli2017fractional,huang2021stable,oechsler2024llmc}.
Motivated by this nonlocal exploration, another line of generative work changes the forward perturbation law itself. Gaussian perturbations have been replaced by non-Gaussian noise, such as Gamma, generalized-Gaussian, Student-$t$, $\alpha$-stable, and compound-Poisson noise~\citep{nachmani2021nongaus,deasy2022heavy,pandey2025heavy,yoon2023lim,shariatian2025dlpm,baule2026jump}.
Once a perturbation law is chosen, its forward transition, denoising target or generalized ``score'', reference distribution, and reverse dynamics must be derived for that choice.
These non-Gaussian models can substantially improve sample diversity, tail coverage, and robustness on imbalanced data, and  potentially can  improve finite-step sampling~\citep{yoon2023lim,shariatian2025dlpm,popov2025improved}.

Existing non-Gaussian diffusion models typically require committing to a special forward noise family so that key ingredients—transition kernels, denoising targets, and the terminal reference distribution—remain analytically tractable. As a result, the learned score, the training objective, and the reverse-time generative dynamics are tightly coupled to that chosen family.
This dependence creates a practical bottleneck: introducing a non-Gaussian perturbation different from the standard Gaussian forward process is possible only for a limited set of noise distributions, and often forces a full redesign of the modeling pipeline. In particular, changing the forward noise generally requires redefining the terminal reference distribution, deriving new denoising or score-matching targets, and re-deriving the reverse-time dynamics. These steps can substantially increase complexity, for example through more involved transition-kernel evaluations, less convenient reference sampling, and bespoke learning targets.

These limitations motivate a fundamental question: \emph{Can we retain the standard Gaussian forward process while constructing reverse-time generative dynamics that incorporate L\'evy-type noise with an arbitrary prescribed L\'evy measure $\nu$, subject to suitable admissibility conditions, and preserve the prescribed time-reversed marginals?}

\begin{figure}[!htbp]
    \centering
    \includegraphics[width=0.78\linewidth]{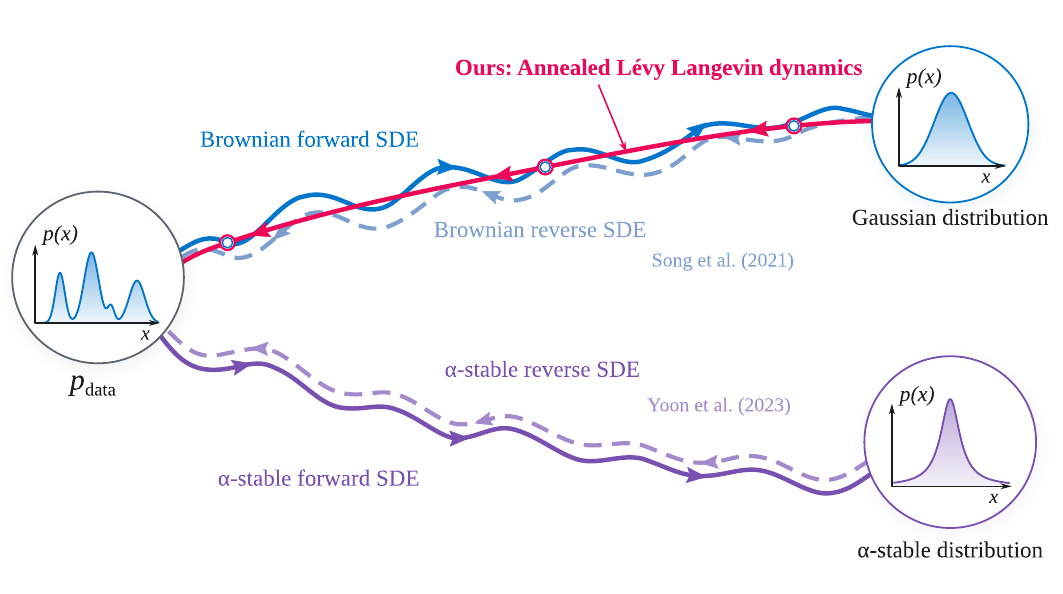}
    \caption{\textbf{Forward noising and generative dynamics.} Standard score-based diffusion uses Gaussian noising with Brownian reverse dynamics, whereas LIM~\citep{yoon2023lim} uses $\alpha$-stable forward noising with L\'evy-driven reverse dynamics. We keep the Gaussian forward process and use L\'evy generative dynamics whose jump measure can be prescribed independently.}
    \label{fig:schematic}
\end{figure}

We address this question by proposing  the \emph{Gaussian--L\'evy Score Model} (GLSM), which retains the standard Gaussian forward diffusion while incorporating a prescribed L\'evy measure into the generative dynamics through a L\'evy-Ito SDE with L\'evy Langevin correctors (LLCs).
The Gaussian forward process provides the same tractable ingredients used by standard score-based models: an explicit transition density, a denoising regression objective, and a simple reference distribution for initialization. Given any L\'evy measure $\nu$, GLSM constructs L\'evy jump-diffusion reverse dynamics whose time marginals match those of the Gaussian forward diffusion. The resulting dynamics are driven by the stein diffusion score and  our new L\'evy score $S_\nu[p_t]$. Leveraging the Gaussian transition density, we derive conditional targets for learning   the  L\'evy score $S_\nu[p_t]$ from the same clean–noisy pairs used in standard denoising score matching, and show that the associated conditional mean equals $S_\nu[p_t]$.
This leads to {\it denoising L\'evy score matching} (DLSM).
Finally, the learned Lévy score is used to build Lévy Langevin correctors (LLCs) that target the Gaussian-smoothed marginals and are annealed over decreasing diffusion times during generation.

\paragraph{Contributions.}
Our contributions are summarized as follows:
\begin{itemize}

    \item \textbf{Gaussian--L\'evy Score Model.}
    We introduce a score-based generative model that retains the standard Gaussian forward diffusion while allowing reverse-time generative dynamics governed by a L\'evy--It\^o SDE with both diffusion and jump components (Theorem~\ref{thm:reverse-family}).
 Central to our construction is the
   L\'evy score $S_\nu[p_t]$,
  a nonlocal analogy to the diffusion score, which provides the drift correction needed to match -- {\it for any prescribed Lévy measure $\nu$} -- the time-marginal distributions of the standard Gaussian forward diffusion.
  When $\nu=0$, our framework recovers the classical reverse-time SDE and probability-flow ODE; when $\nu\ne 0$, it produces discontinuous (jump) trajectories while preserving the same Gaussian marginal path.

    \item \textbf{Denoising L\'evy score matching.}
We develop DLSM, a denoising score-matching objective for learning the L\'evy score $S_{\nu}[p_t]$ from Gaussian perturbations (Theorem~\ref{thm:dlsm}). DLSM takes the form of a (Bregman) regression objective and can be trained using exactly the same clean–noisy pairs as in standard denoising score matching,
with  $X_0\sim p_{\rm data}$ and $X_t\sim p_{0t}(\cdot\mid X_0)$, without requiring non-Gaussian forward noising or alternative reference distributions.

\item \textbf{
Annealed  L\'evy  corrector.}
We construct \emph{pure-jump} L\'evy SDE whose invariant distribution is the Gaussian-smoothed marginal $p_t$, using the learned L\'evy score (Theorem~\ref{thm:llc}). By annealing these correctors over a decreasing sequence of diffusion times, we obtain the full GLSM sampling algorithm (Algorithm~\ref{alg:annealed-llc}).

    \item \textbf{Finite-budget generation.}
Across controlled multimodal and heavy-tailed targets and image-generation benchmarks, GLSM achieves improved mode recovery and sample quality at matched function-evaluation budgets. On imbalanced image datasets, GLSM further improves support coverage and class-conditional fidelity.

\end{itemize}

\section{Gaussian and L\'evy Diffusion Models}
\label{sec:background}

\subsection{Score-Based Diffusion Models}
\label{sec:gaussian-reverse}

GLSM retains the Gaussian forward process together with the learning problem induced by its transition density. A continuous-time score-based model perturbs data with the forward SDE
\begin{equation}
    \dd X_t=f(X_t,t)\,\dd t+g(t)\,\dd W_t,
    \qquad
    X_0\sim p_0=p_{\rm data}.
    \label{eq:score-forward-sde}
\end{equation}
For the variance-exploding (VE), variance-preserving (VP), and related linear SDEs used in practice, the transition density is Gaussian,
\begin{equation}
    p_{0t}(x_t\mid x_0)
    =\N(x_t;\alpha_t x_0,\sigma_t^2I),
    \qquad
    X_t=\alpha_tX_0+\sigma_t\eps,
    \quad \eps\sim\N(0,I).
    \label{eq:gaussian-transition}
\end{equation}
The coefficients are chosen so that the terminal marginal $p_T$ is close to a known Gaussian reference distribution. Although the marginal density $p_t(x)=\int p_0(x_0)p_{0t}(x\mid x_0)\,\dd x_0$ is generally unavailable in closed form,~\eqref{eq:gaussian-transition} allows direct sampling of $X_t$ from any data point $X_0$.

For Gaussian diffusion, the reverse-time SDE depends on the unknown marginal only through its Stein score. For a positive density $p$, let \begin{equation}
    S[p](x):=\nabla_x\log p(x)
    \label{eqn:steinscore}
    \end{equation}
denote the Stein score, which we refer to below simply as the score. Under the standard regularity assumptions, the reverse-time SDE is~\citep{anderson1982reverse,song2021score}
\begin{equation}
    \dd X_t
    =
    \left[f(X_t,t)-g(t)^2S[p_t](X_t)\right]\dd t
    +g(t)\,\dd\widetilde W_t,
    \qquad t:T\to0,
    \label{eq:score-reverse-sde}
\end{equation}
where $\dd t<0$. Estimating $S[p_t]$ is therefore sufficient to simulate the reverse process in~\eqref{eq:score-reverse-sde}.

Gaussian noising makes this estimation problem a regression problem. The conditional score is explicit, $\nabla_{x_t}\log p_{0t}(x_t\mid x_0)=-(x_t-\alpha_tx_0)/\sigma_t^2$, and satisfies
\begin{equation} \label{eq:condscore}
    \E\!\left[
        \nabla_{x_t}\log p_{0t}(X_t\mid X_0)
        \mid X_t=x
    \right]
    =S[p_t](x).
\end{equation}
Denoising score matching (DSM) therefore trains a time-conditioned network by minimizing
\begin{equation}
    \cL_{\rm DSM}(\theta)
    =\E\left[
        \lambda(t)
        \left\|
            S_\theta(X_t,t)
            -\nabla_{x_t}\log p_{0t}(X_t\mid X_0)
        \right\|^2
    \right],
    \label{eq:brownian-dsm}
\end{equation}
where $t$ is drawn from the training distribution, $X_0\sim p_{\rm data}$, and $X_t\sim p_{0t}(\cdot\mid X_0)$~\citep{vincent2011connection,song2019generative,song2021score}. The minimizer of~\eqref{eq:brownian-dsm} satisfies $S_{\theta^\star}(x,t)=S[p_t](x)$ almost surely. GLSM keeps this Gaussian forward process, including its transition densities, noisy marginals $p_t$, and Gaussian terminal distribution. The same Gaussian marginals also admit different generative dynamics: the probability-flow ODE shares the marginals of the reverse SDE, while at a fixed diffusion time the score drives Langevin dynamics with invariant distribution $p_t$.

\subsection{L\'evy--It\^o Diffusion Models}
\label{sec:levy-forward}

L\'evy--It\^o diffusion models introduce nonlocal dynamics by changing the forward perturbation process itself. The L\'evy--It\^o Model (LIM) replaces Brownian motion by an isotropic $\alpha$-stable L\'evy process $L_t^\alpha$~\citep{yoon2023lim},
\begin{equation*}
    \dd X_t
    =
    \mu(X_{t-},t)\,\dd t
    +c(t)\,\dd L_t^\alpha,
    \qquad 1<\alpha<2.
\end{equation*}
The conditional transition law is then $\alpha$-stable rather than Gaussian, and sufficiently strong noising leads to an $\alpha$-stable reference distribution. Thus the forward perturbation law changes both the conditional kernel used for learning and the distribution used to initialize generation.
The score needed by LIM changes with the forward process as well. Its reverse dynamics depends on the fractional score
\begin{equation}
    S_t^{(\alpha)}(x)
    :=
    \frac{(-\Delta)^{(\alpha-2)/2}\nabla p_t(x)}{p_t(x)},
    \label{eq:lim-fractional-score}
\end{equation}
which is learned from $\alpha$-stable perturbations by fractional denoising score matching~\citep{yoon2023lim}.

The exact time-reversal representation derived for LIM~\citep{yoon2023lim} is
\begin{equation}
\begin{aligned}
    \dd\bar X_t
    ={}&
    \left[
        \mu(\bar X_{t+},t)
        -\alpha c(t)^\alpha S_t^{(\alpha)}(\bar X_{t+})
    \right]\dd t
    +c(t)\,\dd\bar L_t^\alpha
    +\dd\bar Z_t,
    \qquad t:T\to0,
\end{aligned}
    \label{eq:lim-reverse}
\end{equation}
In~\eqref{eq:lim-reverse}, $\bar L_t^\alpha$ is an $\alpha$-stable L\'evy process in reverse time and $\bar Z_t$ is a data-dependent finite-variation process whose law depends on density ratios. The practical stochastic sampler in LIM omits $\dd\bar Z_t$, yielding an approximate reverse SDE that can be simulated with the learned fractional score~\citep{yoon2023lim}. Thus in LIM, the $\alpha$-stable transition law, fractional score, reference distribution, and reverse process all arise from the same $\alpha$-stable forward noising process. GLSM keeps the Gaussian forward process instead and introduces the L\'evy measure only through generation.

\section{Gaussian--L\'evy Score Model}
\label{sec:method}

In our method, we
use the  same Gaussian forward SDE~\eqref{eq:score-forward-sde} as in the conventional score-based diffusion models, and denote its marginals as $p_t, ~0\le t\le T$. The standard diffusion score mathching  provides the Stein score $S[p_t]$ required by the classic Gaussian reverse dynamics.
In our new method, however, we
use an admissible L\'evy measure satisfying the stated assumptions (e.g., compound Poisson process and $\alpha$-stable process) in the reversed dynamics by introducing the new  nonlocal score $S_{\nu_t}[p_t]$. In this sectoin, we first characterize the reverse jump-diffusions compatible with the Gaussian marginal path by introducing the L\'evy Langevin corrector, then show how to estimate the  L\'evy score from Gaussian perturbation data. For sampling, we use the learned L\'evy score in fixed-target pure-jump L\'evy Langevin dynamics and anneal these dynamics across the Gaussian marginals.

\subsection{L\'evy Jump-Diffusion Reverse Dynamics}
\label{sec:levy-gaussian}

We begin with the jump noise to be used during generation. Let $\nu$ be a state-independent L\'evy measure satisfying $\int_{\R^d\setminus\{0\}}(1\wedge\|r\|^2)\,\nu(\dd r)<\infty$. For a smooth test function $\varphi$, its jump generator is
\begin{equation*}
    \cL_\nu\varphi(x)
    =
    \int_{\R^d\setminus\{0\}}
    \left[
        \varphi(x+r)-\varphi(x)
        -\chi(r)\,r^\top\nabla\varphi(x)
    \right]\nu(\dd r),
\end{equation*}
where $\chi$ is the truncation indicator function in the L\'evy--Khintchine representation. For finite L\'evy measures we use the equivalent uncompensated convention $\chi\equiv0$ after the usual drift adjustment \citep{applebaum2009levy}.

To construct a reverse process with a prescribed jump measure, we need to express its contribution to the density evolution in terms of $p$. With a given L\'evy measure, $\nu$, \citet{huang2026levyscore,huang2025probability} define the {\it L\'evy score} for each positive smooth density $p$
\begin{equation}
    S_\nu[p](x)
    :=
    -\frac{1}{p(x)}
    \int_{\R^d\setminus\{0\}}
    r\left[
        \int_0^1p(x-\eta r)\,\dd\eta
        -\chi(r)p(x)
    \right]\nu(\dd r).
    \label{eq:levy-score}
\end{equation}
 For isotropic $\alpha$-stable noise,~\eqref{eq:levy-score} reduces, up to the normalization of the stable generator, to~\eqref{eq:lim-fractional-score}.  We apply the same definition pointwise in time to the prescribed family $\{\nu_t\}_{0\le t\le T}$.

Let $h(s)$ denote the Brownian diffusion amplitude used at generation time,  and write    the time-reversed L\'evy measure by  $\overleftarrow{\nu}_s:=\nu_{T-s}$.
 We consider the following generative dynamics on $0\le s \le T$:
\begin{equation}
\label{eq286}
    \dd X_s
    =b(X_{s-},s)\,\dd s+h(s)\,\dd\widetilde W_s+\dd J_s.
\end{equation}
where $J_s$ is a pure-jump process whose compensator is $\overleftarrow{\nu}_s(\dd r)\,\dd s$.

Let $\rho_s$ denote the density of the   L\'evy-Ito SDE \eqref{eq286}. Then $\rho$ satisfies the L\'evy-Fokker-Planck equation  \begin{equation}
    \partial_s \rho_s
    =-
    \nabla\cdot\left[
        \rho_s\left(
            b
            -\frac{h(s)^2}{2}S[\rho_s]
            -S_{\overleftarrow{\nu}_s}[\rho_s]
        \right)
    \right].
    \label{eq:levy-fokker-planck}
\end{equation}

Meanwhile,
the time-reversed density function $\overset{\leftarrow}{p}_s$ for   the forward Gaussian SDE~\eqref{eq:score-forward-sde} satisfies
\begin{equation}
    \partial_s \overset{\leftarrow}{p}_s
    =-
    \nabla\cdot\left[
        \overset{\leftarrow}{p}_s\left(
            -f(\cdot,T-s)
            +\frac{g(T-s)^2}{2}S[\overset{\leftarrow}{p}_s]
        \right)
    \right].
    \label{eq:backward-required-flow}
\end{equation}
Matching~\eqref{eq:levy-fokker-planck} with~\eqref{eq:backward-required-flow} determines the drift  $b$ as the {\it L\'evy Langevian corrector}. This yields a family of reverse processes indexed directly by the generation-time noise $h(s)$ and $\overleftarrow{\nu}_s$.

\begin{theorem}[L\'evy jump-diffusion reverse dynamics]
\label{thm:reverse-family}
Let  $ (p_t)_{0\le t\le T}$ be the density functions for the solution to the It\^o SDE~\eqref{eq:score-forward-sde}. Assume for each $s\in (0,T)$, $\overset{\leftarrow}{p}_s:=p_{T-s}$ is positive and sufficiently regular for $S[\overset{\leftarrow}{p}_s]$ and $S_{\overleftarrow{\nu}_s}[\overset{\leftarrow}{p}_s]$ to be well defined, and that the forward equation associated with the SDE below is well posed and unique in a class containing $\{\overset{\leftarrow}{p}_s:0\le s\le T\}$. For any measurable Brownian amplitude $h(s)$ and any admissible family of L\'evy measures $\overleftarrow{\nu}_s$ satisfying the integrability conditions in Appendix~\ref{app:theory}, define the following L\'evy-Ito SDE with the initial $Y_0\sim p_T$:
{\small
\begin{equation}
\label{345}
    \dd Y_s
    ={}
    \left[
        -f(Y_{s-},T-s)
        +\frac{g(T-s)^2+h(s)^2}{2}S[\overset{\leftarrow}{p}_s](Y_{s-})
        +S_{\overleftarrow{\nu}_s}[\overset{\leftarrow}{p}_s](Y_{s-})
    \right]\dd s
    +h(s)\,\dd\widetilde W_s+\dd J_s,
\end{equation}}
where the jump process $J$ has compensator $\overleftarrow{\nu}_s(\dd r)\,\dd s$. Then $
    \operatorname{Law}(Y_s)=\overset{\leftarrow}{p}_s=p_{T-s},
    \ 0\le s\le T.
$
\end{theorem}

The L\'evy measure $\overleftarrow{\nu}_s$ and Brownian amplitude $h(s)$ above
can be specified by the user
as the freedom of the design strategy.  In particular,  $\overleftarrow{\nu}_s=0$ and $h(s)=g(T-s)$ recovers the standard reverse-time SDE, and  $\overleftarrow{\nu}_s=0$ and $h(s)=0$ gives the probability-flow ODE. A nonzero $\overleftarrow{\nu}_s$ gives discontinuous trajectories without changing the Gaussian marginals. As in existing Gaussian ODE/SDE samplers and same-marginal reverse dynamics in L\'evy models, different generation dynamics can have different finite-step behavior after discretization~\citep{cao2023exploring,popov2025improved}.
The reverse dynamics characterized by Theorem~\ref{thm:reverse-family} and the annealed fixed-target dynamics used in Algorithm~\ref{alg:annealed-llc} provide two distinct sampling constructions, as the latter is not a direct discretization of the former.

\subsection{Denoising L\'evy Score Matching}
\label{sec:learning}

To implement \eqref{345}, we need to estimate the reverse-time Lévy score
$S_{\overleftarrow{\nu}_s}[\overleftarrow{p}_s]$. Since
$\overleftarrow{p}_s=p_{T-s}$ and $\overleftarrow{\nu}_s=\nu_{T-s}$,
it is more convenient to consider   the forward-time score
$S_{\nu_t}[p_t]$ with $t=T-s$. We estimate $S_{\nu_t}[p_t]$
from Gaussian perturbations, where $p_{0t}(\cdot\mid x_0)$ is known. Consider the {\it conditional L\'evy score} $T_{\nu_t}(x_t,x_0;t):=S_{\nu_t}[p_{0t}(\cdot\mid x_0)](x_t)$. The key fact is that, for fixed $\nu_t$,  $p\mapsto p\,S_{\nu_t}[p]$ is a linear map. Applying this linearity to the Gaussian mixture $p_t(x)=\int p_0(x_0)p_{0t}(x\mid x_0)\,\dd x_0$ gives
\begin{equation}
    p_t(x)S_{\nu_t}[p_t](x)
    =
    \int
    p_0(x_0)p_{0t}(x\mid x_0)
    T_{\nu_t}(x,x_0;t)\,\dd x_0.
    \label{eq:levy-denoising-current}
\end{equation}
After division by $p_t(x)$,~\eqref{eq:levy-denoising-current} becomes a conditional-expectation identity directly analogous to
equality \eqref{eq:condscore} in DSM.

\begin{theorem}[Denoising L\'evy-score identity]
\label{thm:dlsm}
Under the integrability conditions in Appendix~\ref{app:learning},
\begin{equation}
    \E\!\left[
        T_{\nu_t}(X_t,X_0;t)
        \mid X_t=x
    \right]
    =S_{\nu_t}[p_t](x)
    \label{eq:levy-denoising-identity}
\end{equation}
for $p_t$-almost every $x$.
\end{theorem}

The identity turns L\'evy-score estimation into the same kind of conditional regression problem used by DSM. Let $D$ be a Bregman divergence on $\R^d$ and train $S_\theta^\nu$ by minimizing
\begin{equation}
    \cL_{\rm DLSM}(\theta)
    =\E\left[
        w(t)
        D\!\left(
            T_{\nu_t}(X_t,X_0;t),
            S_\theta^\nu(X_t,t)
        \right)
    \right],
    \label{eq:dlsm}
\end{equation}
where the expectation uses the same training draws as in DSM~\eqref{eq:brownian-dsm}: diffusion time $t$, $X_0\sim p_{\rm data}$, and $X_t\sim p_{0t}(\cdot\mid X_0)$. Bregman regression is minimized by the conditional mean~\citep{banerjee2005bregman}, so Theorem~\ref{thm:dlsm} gives the minimizer $S_{\theta^\star}^\nu(x,t)=S_{\nu_t}[p_t](x)$ almost surely whenever~\eqref{eq:dlsm} is finite. Choosing a different L\'evy measure changes the conditional target $T_{\nu_t}$ but not the Gaussian sampling procedure; the divergence $D$ can be selected according to the moment properties of the target.

\paragraph{Compound-Poisson jumps.}
For a compound-Poisson measure $\nu_t(\dd r)=\lambda_t\rho_t(\dd r)$, we adopt the uncompensated jump convention, i.e.,  $\chi\equiv0$. Writing $\eps=(X_t-\alpha_tX_0)/\sigma_t\sim\N(0,I)$, the Gaussian transition density gives
the conditional L\'evy score
\begin{equation}
    T_{\nu_t}(\eps,t)
    =
    -\lambda_t
    \int_{\R^d}
    r\int_0^1
    \exp\left(
        \frac{\eta r^\top\eps}{\sigma_t}
        -\frac{\eta^2\|r\|^2}{2\sigma_t^2}
    \right)
    \dd\eta\,\rho_t(\dd r).
    \label{eq:cp-dlsm-target}
\end{equation}
For the isotropic Gaussian jump amplitudes $\rho_t=\N(0,\tau_t^2I)$. Let $\kappa_t:=\tau_t^2/\sigma_t^2$ and $z:=\|\eps\|^2/2$. Evaluating both the $r$- and $\eta$-integrals in~\eqref{eq:cp-dlsm-target} gives
\begin{equation}
    T_{\nu_t}(\eps,t)
    =-
    \frac{\lambda_t\sigma_t}{2}
    e^z z^{-d/2}
    \left[
        \gamma\!\left(\frac d2,z\right)
        -\gamma\!\left(\frac d2,\frac{z}{1+\kappa_t}\right)
    \right]\eps,
    \label{eq:cp-gaussian-target}
\end{equation}
where $\gamma(a,z)=\int_0^z \xi^{a-1}e^{-\xi}\,\dd \xi$ is the lower incomplete gamma function, with~\eqref{eq:cp-gaussian-target} interpreted by continuity at $\eps=0$. Thus the conditional target is available in closed form for isotropic Gaussian jump amplitudes. When the quadratic risk is finite, we use the squared Euclidean divergence $D(a,b)=\|a-b\|^2$; Appendix~\ref{app:learning} gives the derivation of~\eqref{eq:cp-gaussian-target}.

\paragraph{Isotropic $\alpha$-stable jumps.}
Theorem~\ref{thm:dlsm} also applies to infinite-activity measures. For isotropic $\alpha$-stable jumps with $1<\alpha<2$, the Gaussian conditional target has a finite first moment but an infinite second moment,
\begin{equation*}
    \E\|T_\alpha(X_t,X_0;t)\|<\infty,
    \qquad
    \E\|T_\alpha(X_t,X_0;t)\|^2=\infty.
\end{equation*}
The conditional mean in~\eqref{eq:levy-denoising-identity} is therefore well defined, whereas the squared Euclidean loss is not integrable. We instead take $D=D_{\Psi_\delta}$ with $\Psi_\delta(v)=\delta^2(\sqrt{1+\|v\|^2/\delta^2}-1)$. Its linear growth makes the expected loss finite under a first-moment condition, while the minimizer remains the conditional mean. Appendix~\ref{app:learning} gives the explicit conditional target, its tail asymptotics, and the integrability proof.

\subsection{Annealed L\'evy Langevin Dynamics}
\label{sec:generation}

For practical sampling, we instantiate GLSM using fixed-target pure-jump L\'evy Langevin dynamics. For each diffusion time $t$, we   freeze the target marginal $p_t$ and
and Lévy measure $\nu_t$ and evolve an internal-time Markov process whose drift is given by the Lévy score:
\begin{equation}
    \dd Z_\tau
    =S_{\nu_t}[p_t](Z_{\tau-})\,\dd\tau
    +\dd L_\tau^{\nu_t},\quad \tau>0
    \label{eq:levy-langevin-sde}
\end{equation}
where $\tau$ denotes the internal simulation time   and $L_\tau^{\nu_t}$ is a pure-jump L\'evy process with the  (time-homogeneous) L\'evy measure $\nu_t$.
We refer to ~\eqref{eq:levy-langevin-sde} as the \emph{L\'evy Langevin corrector} (LLC), since its dynamics are constructed so that
a prescribed $p_t$.
  is an invariant (target) distribution.
The infinitesimal generator of $Z$ is $(\cA_{\nu_t,p_t}\varphi)(x)=S_{\nu_t}[p_t](x)^\top\nabla\varphi(x)+\cL_{\nu_t}\varphi(x)$
where $\cL_{\nu_t}$ is the generator of the jump process $L^{\nu_t}$.

\begin{theorem}[Ergodicity of the L\'evy Langevin corrector]
\label{thm:llc}
Under the regularity conditions in Appendix~\ref{app:theory}, assume~\eqref{eq:levy-langevin-sde} is well posed, $\psi$-irreducible Harris recurrent, and admits an aperiodic skeleton chain. Then $p_t$ is its unique invariant distribution. Moreover, if $(P_\tau)_{\tau\ge0}$ denotes the associated Markov semi-group for \eqref{eq:levy-langevin-sde}, then
\begin{equation*}
    \|P_\tau(x,\cdot)-p_t\|_{\rm TV}
    \longrightarrow0,
    \qquad \tau\to\infty,
\end{equation*}
for every initial state $x$ in the Harris class.
\end{theorem}
For this fixed-target dynamics, invariance follows directly from the L\'evy-score identity: the adjoint   generator annihilates $p_t$,
\begin{equation}
    \cA_{\nu_t,p_t}^*p_t
    =-\nabla\cdot\!\left(p_t S_{\nu_t}[p_t]\right)
    +\cL_{\nu_t}^*p_t
    =0.
    \label{eq:llc-stationary}
\end{equation}
Under the regularity and Harris assumptions of Theorem~\ref{thm:llc},~\eqref{eq:llc-stationary} identifies $p_t$ as the invariant distribution and yields uniqueness and convergence. This fixed-target L\'evy Langevin construction is closely related to L\'evy-driven MCMC~\citep{simsekli2017fractional,oechsler2024llmc}.

To approach the data distribution, we anneal the fixed-target correctors over a decreasing schedule of diffusion times $T=t_1>t_2>\cdots>t_L=t_{\min}>0$. We initialize with $X\sim\pi\approx p_T$. At each stage $t_i$,
 we run the LLC targeting
$p_{t_i}$, initialized from the output at the previous time level, mirroring the warm-start strategy in annealed Langevin sampling \citep{song2019generative,song2020improved}.
 Since adjacent Gaussian-smoothed marginals correspond to progressively less perturbed targets, the sample produced at $t_i$
  provides an effective initialization for the LLC targeting  $p_{t_{i+1}}$.
  The final  stage  targets $p_{t_{\min}}$, where $t_{\min}$ chosen small enough so that $p_{t_{\min}}$  closely approximates the data distribution. With step size $\eta_i$ and a L\'evy increment $\Delta L_{\eta_i}^{\nu_{t_i}}$, a single Euler update takes the form $X\leftarrow X+\eta_i S_\theta^\nu(X,t_i)+\Delta L_{\eta_i}^{\nu_{t_i}}$. Algorithm~\ref{alg:annealed-llc} summarizes the resulting sampler.

\begin{algorithm}[!htbp]
\caption{GLSM sampling with annealed L\'evy Langevin dynamics}
\label{alg:annealed-llc}
\begin{algorithmic}[1]
\Require L\'evy-score network $S_\theta^\nu$, prior $\pi$, diffusion times $\{t_i\}_{i=1}^L$, step sizes $\{\eta_i\}_{i=1}^L$, numbers of updates $\{M_i\}_{i=1}^L$, L\'evy measures $\{\nu_{t_i}\}_{i=1}^L$
\State $X\sim\pi$
\For{$i=1,\ldots,L$}
    \For{$m=1,\ldots,M_i$}
        \State sample $\Delta L\sim L_{\eta_i}^{\nu_{t_i}}$
        \State $X\gets X+\eta_i S_\theta^\nu(X,t_i)+\Delta L$
    \EndFor
\EndFor
\State \Return $X$
\end{algorithmic}
\end{algorithm}

\section{Numerical Experiments}
\label{sec:experiments}

We evaluate GLSM on controlled distributions and image-generation benchmarks to study three consequences of generation-time L\'evy dynamics: recovery of non-Gaussian structures, sampling efficiency at low NFE, and support coverage under class imbalance. For image experiments, GLSM uses the NCSN++ architecture of~\citet{song2021score} and learns the prescribed L\'evy score with DLSM from Gaussian perturbations. Each GLSM update requires one network evaluation; implementation details are provided in Appendix~\ref{app:experiments}.

\subsection{Controlled Recovery of Non-Gaussian Structures}
\label{sec:synthetic}

\begin{table}[!htbp]
    \centering
    \small
    \setlength{\tabcolsep}{6pt}
    \renewcommand{\arraystretch}{1.08}
    \caption{Recovery of heavy tails and imbalanced modes at fixed sampling budgets.}
    \label{tab:synthetic}
    \begin{tabular}{@{}llcccc@{}}
        \toprule
        Target (NFE) & Metric & SMLD & \makecell{GLSM-CP\\(ours)} & \makecell{GLSM-$\alpha$\\(ours)} & \makecell{GLSM-$\Gamma$\\(ours)} \\
        \midrule
        Cauchy (32) & sliced $W_1$ $\downarrow$ & 1.1130 & \textbf{0.1180} & 0.4000 & 0.1650 \\
                    & tail MSLE $\downarrow$ & 0.0718 & 0.0019 & 0.0058 & \textbf{0.0009} \\
        GMM (128)   & sliced $W_1$ $\downarrow$ & 0.0287 & 0.0163 & \textbf{0.0062} & 0.0198 \\
                    & mode-TV $\downarrow$ & 0.0414 & 0.0244 & \textbf{0.0102} & 0.0381 \\
        \bottomrule
    \end{tabular}
\end{table}

We first consider two controlled targets that isolate the settings in which nonlocal sampling is most visible. A truncated product Cauchy distribution tests recovery of heavy tails, while an imbalanced $3\times3$ Gaussian mixture adapted from~\citet{shariatian2025dlpm} tests recovery of low-mass, separated modes. We compare Brownian SMLD~\citep{song2019generative} with GLSM using compound-Poisson, isotropic $\alpha$-stable jumps, and variance-gamma jumps, denoted GLSM-CP, GLSM-$\alpha$, and GLSM-$\Gamma$, respectively.

\begin{figure}[!htbp]
    \centering
    \includegraphics[width=\linewidth]{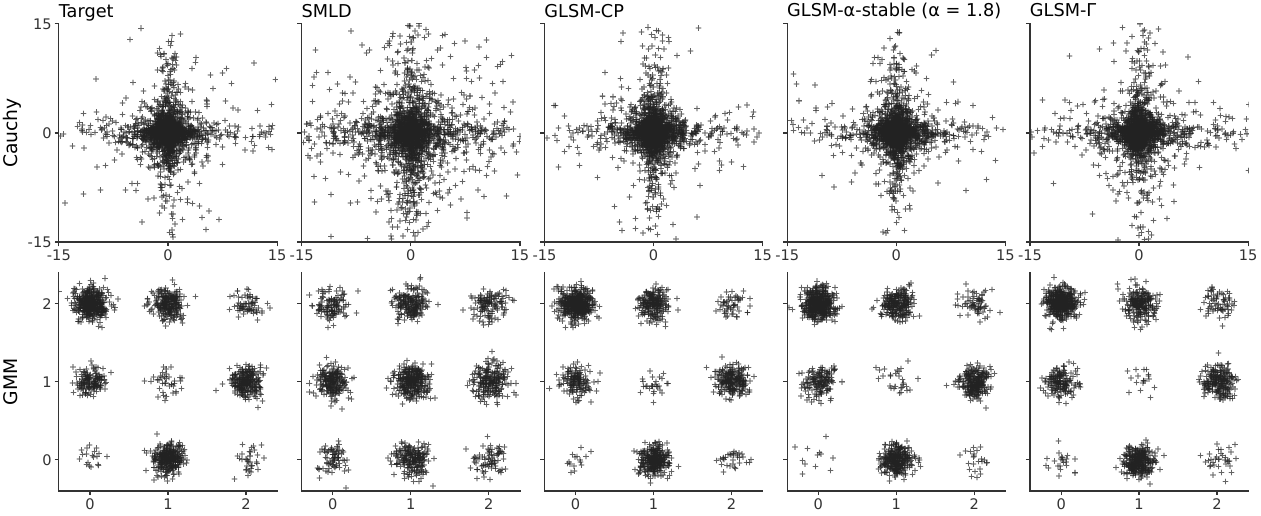}
    \caption{Samples from the controlled targets at the budgets in Table~\ref{tab:synthetic}. GLSM with different jump processes reproduces the heavy tail of the Cauchy target and the low-mass modes of the imbalanced mixture more accurately.}
    \label{fig:2d-showcase}
\end{figure}

All three L\'evy choices improve finite-budget recovery relative to SMLD, with different measures favored by the two targets. On the Cauchy distribution, GLSM-CP achieves the lowest sliced $W_1$, reducing the error by $9.4\times$ at $32$ NFEs, while GLSM-$\Gamma$ achieves the lowest tail MSLE of $0.0009$. On the imbalanced mixture, GLSM-$\alpha$ achieves the lowest sliced $W_1$ and mode-TV, reducing them by $4.6\times$ and $4.1\times$, respectively, at $128$ NFEs. These results illustrate the flexibility of choosing different L\'evy measures while retaining the same Gaussian forward perturbation. The comparison is summarized in Table~\ref{tab:synthetic} and Figure~\ref{fig:2d-showcase}.

\clearpage
\subsection{Sampling Efficiency on Image Data}
\label{sec:image-experiments}

\begin{figure}[!htbp]
    \centering
    \includegraphics[width=\linewidth]{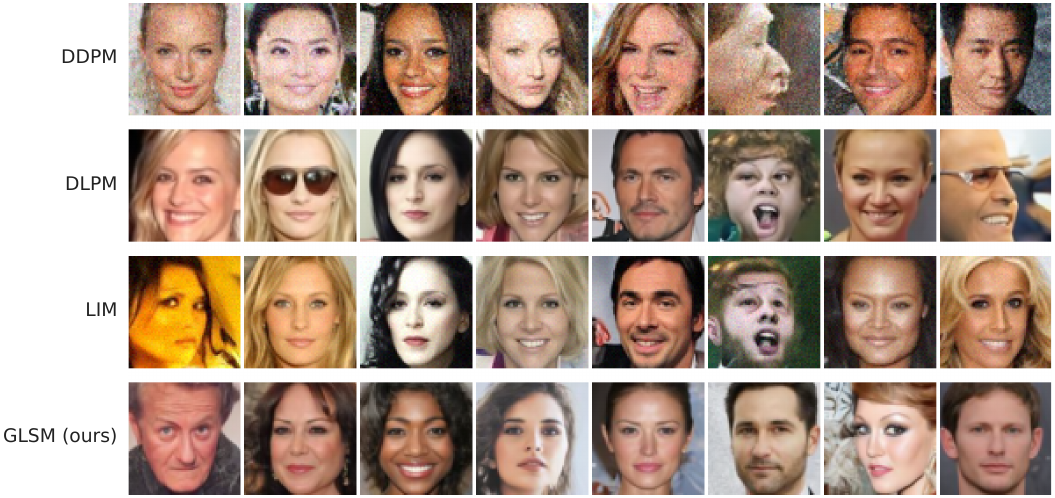}
    \caption{CelebA-64 samples at $64$ NFEs.}
    \label{fig:celeba-nfe}
\end{figure}

\begin{figure}[!htbp]
    \centering
    \includegraphics[width=\linewidth]{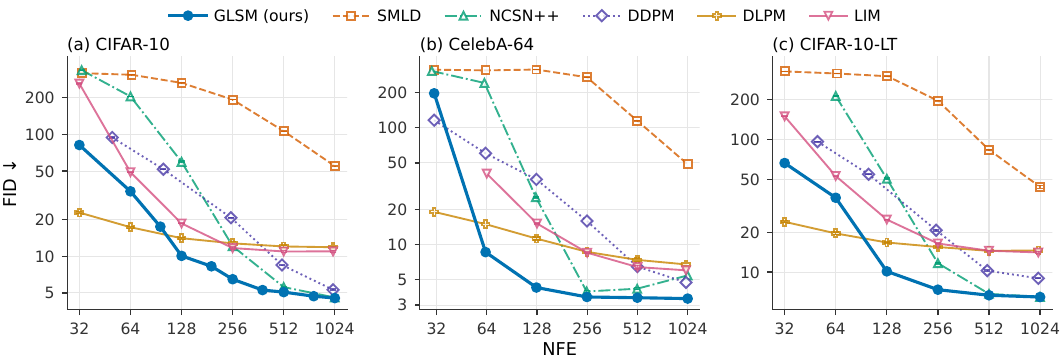}
    \caption{FID versus NFE on image datasets. GLSM reaches lower FID in the low-budget regime on CIFAR-10 and CelebA-64 while using Gaussian perturbations for learning.}
    \label{fig:fid-nfe}
\end{figure}

We next compare GLSM with NCSN++ using predictor--corrector sampling~\citep{song2021score}, DDPM~\citep{ho2020ddpm}, LIM~\citep{yoon2023lim}, and DLPM~\citep{shariatian2025dlpm} on CIFAR-10 and CelebA-64.
Figure~\ref{fig:fid-nfe} shows that GLSM achieves competitive image-generation quality at low function-evaluation budgets, with substantial improvements over Euler-based Brownian samplers at matched NFEs.
On CIFAR-10, GLSM reaches FID $6.47$ at $256$ NFEs, while on CelebA-64 it reaches FID $4.24$ at $128$ NFEs. The FID-versus-NFE curves in Figure~\ref{fig:fid-nfe} show that this improvement persists across the low-budget regime.

The same behavior is visible qualitatively on CelebA-64. At $64$ NFEs, GLSM already produces coherent face samples, while the competing samplers remain visibly degraded at the same budget (Figure~\ref{fig:celeba-nfe}).

\clearpage
\subsection{Long-Tailed Image Generation}
\label{sec:lt-experiments}

\begin{figure}[!htbp]
    \centering
    \includegraphics[width=0.94\linewidth]{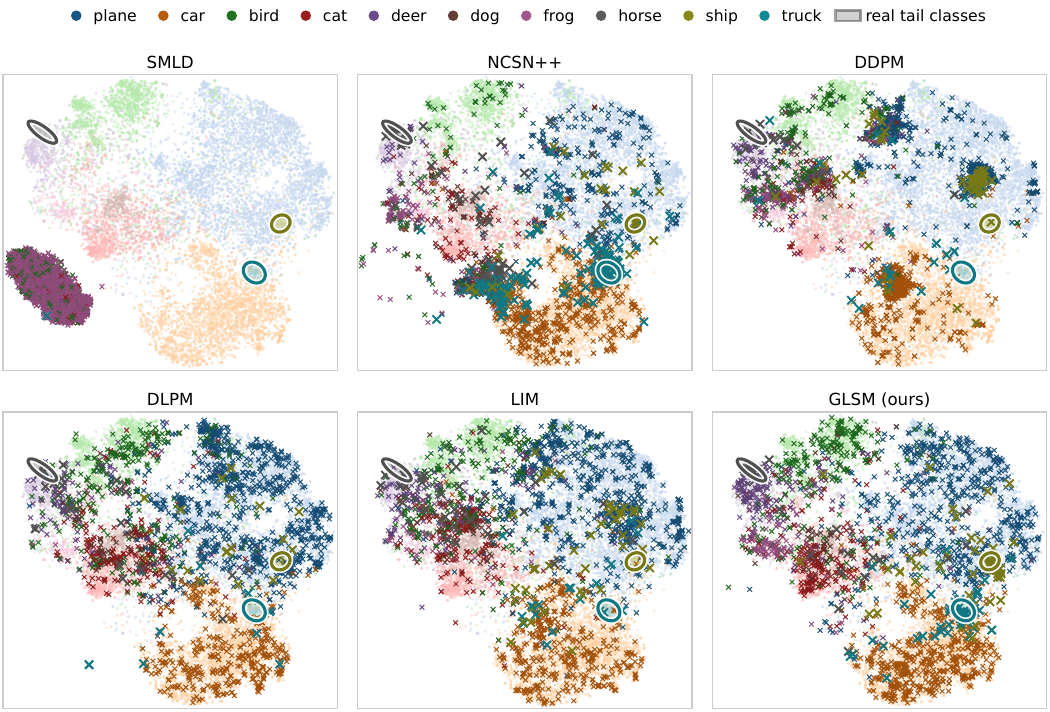}
    \caption{Feature-space visualization of CIFAR-10-LT samples at $128$ NFEs. GLSM samples overlap broadly with the real-data support.}
    \label{fig:lt-tsne}
\end{figure}

We finally evaluate GLSM on CIFAR-10-LT, the class-imbalanced benchmark studied by LIM and DLPM~\citep{yoon2023lim,shariatian2025dlpm}. We evaluate long-tailed generation through support coverage and class-conditional sample quality. Figure~\ref{fig:lt-tsne} visualizes the generated and real-data supports in Inception feature space, while Table~\ref{tab:cifar-lt-summary} provides the corresponding quantitative comparison.

\begin{table}[!htbp]
    \centering
    \small
    \setlength{\tabcolsep}{7pt}
    \renewcommand{\arraystretch}{1.08}
    \caption{CIFAR-10-LT generation near $128$ NFEs.}
    \label{tab:cifar-lt-summary}
    \begin{tabular}{@{}lcccc@{}}
        \toprule
        Method
        & Recall $\uparrow$
        & Coverage $\uparrow$
        & \makecell{Tail-3\\Coverage $\uparrow$}
        & \makecell{Avg. class\\FID $\downarrow$} \\
        \midrule
        GLSM (ours) & \textbf{0.687} & \textbf{0.868} & \textbf{0.967} & \textbf{10.8} \\
        DLPM        & 0.603 & 0.779 & 0.629 & 48.5 \\
        LIM         & 0.602 & 0.659 & 0.549 & 44.6 \\
        NCSN++      & 0.596 & 0.552 & 0.845 & 59.4 \\
        DDPM        & 0.372 & 0.321 & 0.293 & 69.3 \\
        \bottomrule
    \end{tabular}
\end{table}

GLSM improves support coverage and class-conditional quality on the long-tailed distribution. Tail-3 coverage reaches $0.967$, and GLSM obtains the highest recall and coverage in Table~\ref{tab:cifar-lt-summary}. After equalizing generated class counts, GLSM obtains the lowest class-wise FID in all ten classes, with a mean of $10.8$ compared with $44.6$ for LIM.
We further examine the choice of the generative L\'evy measure on CIFAR-10 and CIFAR-10-LT. Using a truncated $\alpha$-stable jump, GLSM achieves an FID of $11.20$ on CIFAR-10 and an FID$_{\mathrm{LT}}$ of $9.50$ on CIFAR-10-LT at $128$ NFEs with $\alpha=1.0$, compared with $10.07$ and $10.13$ for Gaussian compound-Poisson jumps, respectively. Implementation details are provided in Appendix~\ref{app:stable-image}, and the quantitative comparison is reported in Table~\ref{tab:app-stable-image}.

\clearpage
\section{Conclusion}
We introduced the Gaussian--L\'evy Score Model (GLSM), showed how to incorporate   L\'evy jump mechanisms into the sampling process for the generative models  while retaining the standard Gaussian   diffusion forward process. For an arbitrary prescribed L\'evy measure, we construct the corresponding time-reversed  L\'evy-Ito SDE (Theorem \ref{thm:reverse-family}) by introducing  L\'evy Langevin correctors (LLC) that enforce exact consistency of the marginals.
To make the construction practical, we proposed DLSM to learn   the
  L\'evy score required by LLC  using  the same Gaussian clean--noisy training pairs as in  standard denoising score matching. Building on the learned score, we further developed annealed pure-jump
  L\'evy Langevin dynamics as a flexible sampling mechanism.
Across controlled targets and image-generation benchmarks, our approach improves tail behavior and mode-mass recovery, enhances low-NFE sample quality, and increases support coverage and class-conditional fidelity under severe class imbalance at matched NFE budgets.
These results position the generative jump law as an additional, user-controllable design dimension alongside the diffusion. Promising directions for future work include designing structured and data-adaptive L\'evy measures, developing discretizations and solvers tailored to jump dynamics, and establishing sharper theory connecting jump-law choices to mixing, coverage, and sample quality.

\phantomsection
\addcontentsline{toc}{section}{References}
\bibliographystyle{plainnat}
\bibliography{references}

\clearpage
\appendix

\section{L\'evy Score and Generative Dynamics}
\label{app:theory}

Section~\ref{sec:levy-gaussian} uses the divergence representation of the adjoint jump operator to construct Brownian--L\'evy dynamics with the Gaussian marginal path, while Section~\ref{sec:generation} uses the same representation to identify the invariant distribution of the L\'evy Langevin process. We derive this representation first and then prove Theorems~\ref{thm:reverse-family} and~\ref{thm:llc}.

\subsection{Divergence form of the adjoint jump operator}
\label{app:levy-score-derivation}

Let $\nu$ be a L\'evy measure on $\R^d\setminus\{0\}$ satisfying $\int_{\R^d\setminus\{0\}}(1\wedge\|r\|^2)\,\nu(\dd r)<\infty$, and let $\chi$ be the truncation function used in the L\'evy--Khintchine representation. For a smooth test function $\varphi$,
\begin{equation*}
    (\cL_\nu\varphi)(x)
    =
    \int_{\R^d\setminus\{0\}}
    \left[\varphi(x+r)-\varphi(x)-\chi(r)r^\top\nabla\varphi(x)\right]\nu(\dd r).
\end{equation*}
For finite L\'evy measures, the compound-Poisson calculations below use the equivalent uncompensated convention $\chi\equiv0$ together with the corresponding drift convention.

Let $p$ be a positive density. We assume that the vector integral in Eq.~\eqref{eq:levy-score} exists under the chosen truncation convention and that differentiation may be interchanged with the L\'evy integral. The adjoint operator is then
\begin{equation*}
    \cL_\nu^*p(x)
    =
    \int_{\R^d\setminus\{0\}}
    \left[p(x-r)-p(x)+\chi(r)r^\top\nabla p(x)\right]\nu(\dd r).
\end{equation*}
Using
\begin{equation*}
    p(x-r)-p(x)
    =
    -\nabla\cdot\left(r\int_0^1p(x-\eta r)\,\dd\eta\right),
\end{equation*}
we obtain
\begin{equation*}
    \cL_\nu^*p(x)
    =
    -\nabla\cdot
    \int_{\R^d\setminus\{0\}}
    r\left[\int_0^1p(x-\eta r)\,\dd\eta-\chi(r)p(x)\right]\nu(\dd r).
\end{equation*}
The definition in Eq.~\eqref{eq:levy-score} therefore gives $\cL_\nu^*p=\nabla\cdot(p\,S_\nu[p])$. It also shows directly that $p\,S_\nu[p]$ is linear in $p$, which is the property used in Theorem~\ref{thm:dlsm}.

For the isotropic stable normalization $\cL_\alpha=-(-\Delta)^{\alpha/2}$,
\begin{equation*}
    \cL_\alpha^*p
    =
    -(-\Delta)^{\alpha/2}p
    =
    \nabla\cdot\left[(-\Delta)^{(\alpha-2)/2}\nabla p\right].
\end{equation*}
Hence the L\'evy score reduces, up to the normalization of the stable generator, to the fractional score in Eq.~\eqref{eq:lim-fractional-score}.

\subsection{Proof of Theorem~\ref{thm:reverse-family}}
\label{app:reverse-family-proof}

For the time-dependent family $\{\nu_s\}_{0\le s\le T}$, assume that $s\mapsto\nu_s(B)$ is measurable for every Borel set $B$ bounded away from the origin and that
\begin{equation*}
    \int_0^T\int_{\R^d\setminus\{0\}}(1\wedge\|r\|^2)\,\nu_s(\dd r)\,\dd s<\infty.
\end{equation*}
We also assume that the integrals defining $S_{\nu_s}[q_s]$ exist and that the interchanges used in the preceding subsection hold for $q_s$. These are the integrability conditions referred to in Theorem~\ref{thm:reverse-family}.

The Gaussian forward SDE implies Eq.~\eqref{eq:backward-required-flow} for $q_s=p_{T-s}$. For the Brownian--L\'evy process in Theorem~\ref{thm:reverse-family}, the Fokker--Planck equation has the form in Eq.~\eqref{eq:levy-fokker-planck}. Substituting the drift from the theorem gives
\begin{equation*}
    b(\cdot,s)
    -\frac{h(s)^2}{2}S[q_s]
    -S_{\nu_s}[q_s]
    =
    -f(\cdot,T-s)+\frac{g(T-s)^2}{2}S[q_s].
\end{equation*}
Its forward equation is therefore exactly Eq.~\eqref{eq:backward-required-flow}. Since $Y_0\sim p_T=q_0$, uniqueness of the forward equation in the class specified by Theorem~\ref{thm:reverse-family} yields $\operatorname{Law}(Y_s)=q_s=p_{T-s}$ for every $0\le s\le T$.
\hfill$\square$

\subsection{Proof of Theorem~\ref{thm:llc}}
\label{app:llc-proof}

Fix $t$ and let $(P_\tau)_{\tau\ge0}$ be the Markov semigroup generated by $\cA_{\nu_t,p_t}$. The regularity conditions in Theorem~\ref{thm:llc} include conservativity of this semigroup and $p_t\in\mathcal D(\cA_{\nu_t,p_t}^*)$. By Eq.~\eqref{eq:levy-score},
\begin{equation*}
    \cA_{\nu_t,p_t}^*p_t
    =
    -\nabla\cdot\left(p_t S_{\nu_t}[p_t]\right)+\cL_{\nu_t}^*p_t
    =0.
\end{equation*}
Therefore
\begin{equation*}
    \frac{\dd}{\dd\tau}P_\tau^*p_t
    =
    P_\tau^*\cA_{\nu_t,p_t}^*p_t
    =0,
\end{equation*}
so $P_\tau^*p_t=p_t$ for every $\tau\ge0$. Thus $p_t$ is invariant. The $\psi$-irreducibility and Harris recurrence assumed in Theorem~\ref{thm:llc} make this invariant probability distribution unique, and the aperiodic skeleton assumption gives the stated total-variation convergence.
\hfill$\square$

\section{Denoising L\'evy Score Matching}
\label{app:learning}

Section~\ref{sec:learning} reduces estimation of $S_{\nu_t}[p_t]$ to regression against the L\'evy score of the Gaussian perturbation kernel. We first prove the denoising identity and then derive the conditional targets used for compound-Poisson and isotropic stable measures.

\subsection{Proof of Theorem~\ref{thm:dlsm}}
\label{app:dlsm-proof}

Fix $t$ and assume that $T_{\nu_t}(X_t,X_0;t)$ is integrable and that the L\'evy integral in Eq.~\eqref{eq:levy-score} may be interchanged with the mixture defining $p_t$. Since $p\,S_{\nu_t}[p]$ is linear in $p$,
\begin{equation*}
    p_t(x)S_{\nu_t}[p_t](x)
    =
    \int p_0(x_0)p_{0t}(x\mid x_0)T_{\nu_t}(x,x_0;t)\,\dd x_0,
\end{equation*}
which is Eq.~\eqref{eq:levy-denoising-current}. Dividing by $p_t(x)$ turns the factor $p_0(x_0)p_{0t}(x\mid x_0)/p_t(x)$ into the conditional density of $X_0$ given $X_t=x$. Hence
\begin{equation*}
    \E\!\left[T_{\nu_t}(X_t,X_0;t)\mid X_t=x\right]
    =S_{\nu_t}[p_t](x)
\end{equation*}
for $p_t$-almost every $x$, proving Theorem~\ref{thm:dlsm}.
\hfill$\square$

\subsection{Compound-Poisson targets under Gaussian perturbations}
\label{app:cp-targets}

Let $\nu_t(\dd r)=\lambda_t\rho_t(\dd r)$ and use the uncompensated convention $\chi\equiv0$. With $X_t=\alpha_tX_0+\sigma_t\eps$ and $\eps\sim\N(0,I)$, the Gaussian transition density satisfies
\begin{equation*}
    \frac{p_{0t}(X_t-\eta r\mid X_0)}{p_{0t}(X_t\mid X_0)}
    =
    \exp\left(\frac{\eta r^\top\eps}{\sigma_t}-\frac{\eta^2\|r\|^2}{2\sigma_t^2}\right).
\end{equation*}
Substitution into Eq.~\eqref{eq:levy-score} gives Eq.~\eqref{eq:cp-dlsm-target}.

The integrability assumption in Theorem~\ref{thm:dlsm} follows from a first moment of the jump-amplitude distribution. For fixed $r$ and $\eta$,
\begin{equation*}
    \E_\eps \left[\exp\left(\frac{\eta r^\top\eps}{\sigma_t}-\frac{\eta^2\|r\|^2}{2\sigma_t^2}\right) \right]=1.
\end{equation*}
Tonelli's theorem and the triangle inequality then give
\begin{equation*}
    \E_\eps\|T_{\nu_t}(\eps,t)\|
    \le
    \lambda_t\int_{\R^d}\|r\|\,\rho_t(\dd r).
\end{equation*}
Thus $T_{\nu_t}(\eps,t)$ is integrable whenever $\rho_t$ has a finite first moment.

\paragraph{Isotropic Gaussian jump amplitudes.}
Let $R\sim\N(0,\tau_t^2I)$, $\kappa_t=\tau_t^2/\sigma_t^2$, and $z=\|\eps\|^2/2$, as in Section~\ref{sec:learning}. For fixed $\eta$, completing the square gives
\begin{equation*}
    \E_R\left[R\exp\left(\frac{\eta R^\top\eps}{\sigma_t}-\frac{\eta^2\|R\|^2}{2\sigma_t^2}\right)\right]
    =
    \frac{\eta\tau_t^2}{\sigma_t}(1+\kappa_t\eta^2)^{-d/2-1}
    \exp\left(\frac{\kappa_t\eta^2z}{1+\kappa_t\eta^2}\right)\eps.
\end{equation*}
Hence Eq.~\eqref{eq:cp-dlsm-target} becomes
\begin{equation*}
    T_{\nu_t}(\eps,t)
    =
    -\frac{\lambda_t\tau_t^2}{\sigma_t}\eps
    \int_0^1\eta(1+\kappa_t\eta^2)^{-d/2-1}
    \exp\left(\frac{\kappa_t\eta^2z}{1+\kappa_t\eta^2}\right)\dd\eta.
\end{equation*}
Define
\begin{equation*}
    I_t(z)
    :=
    \int_0^1\eta(1+\kappa_t\eta^2)^{-d/2-1}
    \exp\left(\frac{\kappa_t\eta^2z}{1+\kappa_t\eta^2}\right)\dd\eta.
\end{equation*}
The substitution $y=z/(1+\kappa_t\eta^2)$ yields
\begin{equation*}
    I_t(z)
    =
    \frac{e^z z^{-d/2}}{2\kappa_t}
    \left[\gamma\left(\frac d2,z\right)-\gamma\left(\frac d2,\frac{z}{1+\kappa_t}\right)\right].
\end{equation*}
Since $\tau_t^2/(\sigma_t\kappa_t)=\sigma_t$, substitution gives Eq.~\eqref{eq:cp-gaussian-target}.

\subsection{Isotropic stable targets and Bregman regression}
\label{app:stable-targets}

For the isotropic stable generator $\cL_\alpha=-(-\Delta)^{\alpha/2}$, let $\phi(z)=(2\pi)^{-d/2}e^{-\|z\|^2/2}$. Set $a=(d+\alpha)/2$, $b=d/2+1$, and $c_{\alpha,d}=2^{\alpha/2-1}\Gamma(a)/\Gamma(b)$. Fourier inversion gives
\begin{equation*}
    \mathcal F\!\left[p\,S_\alpha[p]\right](\xi)
    =
    i\xi\,\|\xi\|^{\alpha-2}\mathcal F[p](\xi),
\end{equation*}
so for the standard Gaussian density,
\begin{equation*}
    \phi(z)S_\alpha[\phi](z)
    =
    -(2\pi)^{-d/2}c_{\alpha,d}\,z\,{}_1F_1\left(a;b;-\frac{\|z\|^2}{2}\right).
\end{equation*}
For $p_{0t}(x\mid x_0)=\sigma_t^{-d}\phi((x-\alpha_tx_0)/\sigma_t)$ and $\eps=(x-\alpha_tx_0)/\sigma_t$, scaling of the fractional operator gives
\begin{equation*}
    T_\alpha(\eps,t)
    =
    -c_{\alpha,d}\sigma_t^{1-\alpha}\eps e^{\|\eps\|^2/2}
    {}_1F_1\left(a;b;-\frac{\|\eps\|^2}{2}\right).
\end{equation*}
This is the explicit Gaussian conditional target referred to in Section~\ref{sec:learning}.

For $1<\alpha<2$, we have $b-a=1-\alpha/2>0$. The large-negative-argument asymptotic of the Kummer function gives, with $r=\|\eps\|$,
\begin{equation*}
    {}_1F_1\left(a;b;-\frac{r^2}{2}\right)
    \asymp C_{a,b}r^{-d-\alpha},
    \qquad r\to\infty.
\end{equation*}
Therefore
\begin{equation*}
    \|T_\alpha(\eps,t)\|
    \asymp C_{\alpha,d,t}e^{r^2/2}r^{1-d-\alpha}.
\end{equation*}
Near the origin, $T_\alpha(\eps,t)=O(r)$. Under $\eps\sim\N(0,I)$, the radial integral for the first moment behaves as $\int^\infty r^{-\alpha}\,\dd r$, whereas the second moment retains an $e^{r^2/2}$ factor. Hence $\E\|T_\alpha\|<\infty$ and $\E\|T_\alpha\|^2=\infty$ for $1<\alpha<2$, as stated in Section~\ref{sec:learning}.

The finite first moment is sufficient for the Bregman objective used there. Let $T$ be an integrable vector target, let $X$ be the conditioning variable, and write $m(X)=\E[T\mid X]$. For $\Psi_\delta(v)=\delta^2(\sqrt{1+\|v\|^2/\delta^2}-1)$, the associated Bregman divergence satisfies
\begin{equation*}
    \E[D_{\Psi_\delta}(T,z)\mid X]
    =
    \E[\Psi_\delta(T)\mid X]-\Psi_\delta(m(X))+D_{\Psi_\delta}(m(X),z).
\end{equation*}
Strict convexity makes $m(X)$ the unique minimizer of the conditional risk~\citep{banerjee2005bregman}. The bounds $\|\nabla\Psi_\delta(z)\|\le\delta$ and $\Psi_\delta(y)\le\delta\|y\|$ further imply
\begin{equation*}
    0\le D_{\Psi_\delta}(y,z)\le2\delta\|y\|+\delta^2.
\end{equation*}
Thus $\E\|T\|<\infty$ is sufficient for finite population risk. Applying this result to the stable conditional target proves the claims following Theorem~\ref{thm:dlsm}.

\section{Compound-Poisson Increments}
\label{app:generation}

Algorithm~\ref{alg:annealed-llc} requires an increment of the L\'evy process with measure $\nu_{t_i}$ over one numerical step. For $\nu_{t_i}(\dd r)=\lambda_i\rho_i(\dd r)$ under the uncompensated convention, draw $N_i\sim\operatorname{Poisson}(\lambda_i\eta_i)$. Conditional on $N_i$, draw $R_{i,1},\ldots,R_{i,N_i}\stackrel{\rm iid}{\sim}\rho_i$. Then
\begin{equation*}
    \Delta L_{\eta_i}^{\nu_{t_i}}
    =
    \sum_{k=1}^{N_i}R_{i,k}.
\end{equation*}
Substituting this increment into the update in Algorithm~\ref{alg:annealed-llc} gives
\begin{equation*}
    X
    \leftarrow
    X+\eta_i S_\theta^\nu(X,t_i)+\sum_{k=1}^{N_i}R_{i,k}.
\end{equation*}
Thus Algorithm~\ref{alg:annealed-llc} samples jumps from the same measure $\nu_{t_i}$ that defines the score $S_{\nu_{t_i}}[p_{t_i}]$.

\section{Additional Experimental Details and Results}
\label{app:experiments}

This appendix provides the implementation and evaluation details for Section~\ref{sec:experiments}, together with supplementary results that expand the controlled, low-NFE image, and CIFAR-10-LT comparisons.

\subsection{Controlled Distributions}
\label{app:controlled}

\subsubsection{Targets and Training}

\paragraph{Truncated Cauchy target.}
Following~\citet{gan2026weighted}, we use independent Cauchy coordinates truncated to $[-15,15]$, with joint density
\begin{equation*}
p_{\mathrm C}(x)=\prod_{j=1}^{2}\frac{\mathbf{1}_{\{|x_j|\leq15\}}}{2\arctan(15)(1+x_j^2)}.
\end{equation*}
Training and sampling are performed in coordinates $z=x/15$; generated samples are mapped back to the original coordinates before evaluation and are not clipped to the target support.

\paragraph{Imbalanced Gaussian mixture.}
We use the nine-component mixture adapted from~\citet{shariatian2025dlpm}. Its means are $(i,j)$ for $i,j\in\{0,1,2\}$, with common covariance $0.1^2I_2$. In row-major order, with $i$ as the outer index, the mixture weights are
\begin{equation*}
(\pi_1,\ldots,\pi_9)=(0.01,0.10,0.30,0.20,0.02,0.15,0.02,0.15,0.05).
\end{equation*}
We use model coordinates $z=x-(1,1)$ and evaluate in the original coordinates. Independent training, validation, and test sets contain $200{,}000$, $100{,}000$, and $200{,}000$ samples for each target. All methods use the same cached splits.

\paragraph{Synthetic score models.}
The Brownian-score and L\'evy-score models use separate noise-conditioned residual multilayer perceptrons with width $256$, four residual blocks, and $830{,}723$ parameters each. Both use Fourier embeddings of the log-noise level and the output parameterization
\begin{equation*}
    S_\theta=v_\theta\exp(\operatorname{clip}(m_\theta,-25,25)).
\end{equation*}
The Brownian model predicts $S_\theta^{\mathrm B}(x,\sigma)=\sigma\widehat{s}_{\mathrm B}(x,\sigma)$ and is trained by denoising score matching~\citep{vincent2011connection}. For stable index $\alpha$, the L\'evy-score model predicts $S_\theta^\alpha(x,\sigma)=\sigma^{\alpha-1}\widehat{s}_\alpha(x,\sigma)$.
Both models use Gaussian perturbations $X_\sigma=X_0+\sigma\varepsilon$, with $\varepsilon\sim\mathcal{N}(0,I_2)$ and $\log\sigma$ sampled uniformly over $[\log(\sigma_{\min}/2),\log4.5]$.

\paragraph{Stable DLSM objective.}
For each $\alpha\in\{1.5,1.7,1.8,1.9\}$, we train a separate model using the Gaussian conditional stable target derived in Appendix~\ref{app:learning}. Let $\widetilde{T}_\alpha=\sigma^{\alpha-1}T_\alpha$ denote the rescaled target. We minimize
\begin{equation*}
\mathbb{E}\!\left[D_{\Psi_3}\!\left(\widetilde{T}_\alpha,S_\theta^\alpha(X_\sigma,\sigma)\right)\right],
\qquad
\Psi_3(v)=9\left(\sqrt{1+\|v\|^2/9}-1\right).
\end{equation*}
The implementation omits the target-only term $\Psi_3(\widetilde{T}_\alpha)$ during optimization and evaluates the target coefficient in log coordinates, with an upper exponent guard of $300$ to avoid overflow.

\subsubsection{Sampling}

Synthetic samplers start from $\mathcal{N}(0,\sigma_{\max}^2I_2)$ and traverse a decreasing geometric noise schedule with one update at each selected level. The Cauchy experiments use $(\sigma_{\max},\sigma_{\min})=(0.3,10^{-3})$, and the Gaussian-mixture experiments use $(1.5,10^{-2})$.

\paragraph{Compound-Poisson LLC.}
At noise level $\sigma$, Gaussian jump amplitudes have variance $v_\sigma=a_0^2\sigma^2/d$ and intensity $\lambda_\sigma=2/v_\sigma$. A jump has root-mean-square length $a_0\sigma$, and the accumulated jump covariance per unit time is $2I_d$. The synthetic update is
\begin{equation}
X^+=X+\Pi_{10\eta\sigma}\!\left(h\widehat{s}_{\nu_\sigma}(X)\right)+\sqrt{Nv_\sigma}\,Z,
\qquad h=(\eta\sigma)^2,
\label{eq:app-synthetic-update}
\end{equation}
where $N\sim\operatorname{Poisson}(2h/v_\sigma)$ and $Z\sim\mathcal{N}(0,I_d)$ are independent, $\Pi_R(z)=z\min\{1,R/\|z\|\}$ for $z\neq0$, and $\Pi_R(0)=0$. Conditional on $N$, the Gaussian jump sum has covariance $Nv_\sigma I_d$, so the compound-Poisson increment is sampled exactly. Synthetic SMLD uses the same drift cap, with $\widehat{s}_{\mathrm B}$ replacing $\widehat{s}_{\nu_\sigma}$ and $\sqrt{2h}Z$ replacing the jump increment. Neither synthetic sampler applies final denoising.

\paragraph{Stable LLC.}
The stable sampler uses $h=(\eta\sigma)^\alpha$ and the learned field $\widehat{s}_\alpha=\sigma^{1-\alpha}S_\theta^\alpha$. If $U_{\alpha/2}$ is a positive stable variable with Laplace transform $\mathbb{E}e^{-tU_{\alpha/2}}=e^{-t^{\alpha/2}}$, the implemented update is
\begin{equation*}
X^+=X+\Pi_{10\eta\sigma}\!\left(h\widehat{s}_\alpha(X,\sigma)\right)+h^{1/\alpha}\sqrt{2\min\{U_{\alpha/2},10\}}\,Z.
\end{equation*}
The positive-stable scale-mixture representation gives an isotropic stable increment with characteristic function $\exp(-h\|\xi\|^\alpha)$. We cap $U_{\alpha/2}$ at $10$ in the numerical sampler and keep this value fixed across budgets and random seeds.

\paragraph{Variance-gamma LLC.}
We additionally consider a truncated variance-gamma L\'evy process, obtained by subordinating Brownian motion with a truncated Gamma subordinator. At noise level $\sigma$, its L\'evy measure is
$$\nu_\sigma^\Gamma(\dd r)=\lambda_\sigma\int_0^{w_{\max}}\mathcal{N}(0,wI_d)(\dd r)\frac{e^{-w/v_\Gamma}}{w} \dd w,$$
where $w_{\max}=a_{\mathrm{net}}^2\sigma^2/d$, $v_\Gamma=w_{\max}/c$, and $\lambda_\sigma=2/[v_\Gamma(1-e^{-c})]$, ensuring $\int rr^\top\nu_\sigma^\Gamma(\dd r)=2I_d$.
Increments are generated as $\sqrt{G}Z$, where $Z\sim\mathcal{N}(0,I_d)$ and $G$ is obtained by sampling the Gamma-subordinator jumps above a small cutoff and approximating the remaining small-jump contribution by its mean.

\paragraph{Parameter selection.}
The step-size parameter $\eta$ is selected separately for each method and budget by validation sliced $W_1$. The compound-Poisson scale is selected from $a_0\in\{4,6,8\}$, and the stable index from $\alpha\in\{1.5,1.7,1.8,1.9\}$ by averaging validation log-sliced-$W_1$ over budgets $16,32,64,128,256$. The selected $a_0$ and $\alpha$ are then held fixed across budgets. Table~\ref{tab:app-synthetic-settings} gives the settings used for the main-text operating points.

\begin{table}[!htbp]
\centering
\footnotesize
\setlength{\tabcolsep}{3pt}
\caption{Synthetic sampling settings for Table~\ref{tab:synthetic}. The four $\eta$ columns correspond to SMLD, GLSM-CP, GLSM-$\alpha$, and GLSM-$\Gamma$.}
\label{tab:app-synthetic-settings}
\begin{tabular}{@{}lrrrrrrrrrr@{}}
\toprule
Target & NFE & $\sigma_{\max}$ & $\sigma_{\min}$ & $a_0^{\mathrm{CP}}$ & $\alpha$ & $(a_{\mathrm{net}},c)$ & $\eta_{\mathrm B}$ & $\eta_{\mathrm{CP}}$ & $\eta_\alpha$ & $\eta_\Gamma$ \\
\midrule
Cauchy & 32 & 0.3 & $10^{-3}$ & 8 & 1.5 & $(8,1)$ & 1.25 & 1.25 & 0.4942 & 1.25 \\
GMM & 128 & 1.5 & $10^{-2}$ & 4 & 1.7 & $(8,4)$ & 0.7861 & 0.4942 & 0.4942 & 0.7861 \\
\bottomrule
\end{tabular}
\end{table}

\subsubsection{Evaluation}

Each synthetic operating point uses $50{,}000$ generated samples for each of ten seeds, $101$--$110$, and is evaluated against the independent test split. Metrics are computed separately for each seed after undoing the model-space transformation. Sliced $W_1$ is approximated with $256$ uniformly sampled directions $\theta_k$ on the unit circle:
\begin{equation*}
\widehat{\mathrm{SW}}_1(\widehat{P},\widehat{Q})=\frac{1}{256}\sum_{k=1}^{256}W_1\!\left((\theta_k^\top)_\#\widehat{P},(\theta_k^\top)_\#\widehat{Q}\right).
\end{equation*}
The one-dimensional distances are computed by quantile interpolation on a common grid. At most $100{,}000$ reference points are used, and projection and reference-subsampling seeds are shared across methods for each evaluation seed.

For the truncated Cauchy target, the exact quantile function of $|X_j|$ is $Q(u)=\tan(u\arctan15)$. For $512$ equally spaced values $u_k$ from $0.95$ to $0.9995$, we compute
\begin{equation*}
\mathrm{MSLE}_{\mathrm{tail}}=\frac{1}{2\cdot512}\sum_{j=1}^{2}\sum_{k=1}^{512}\left[\log\max\{\widehat{Q}_j(u_k),10^{-12}\}-\log Q(u_k)\right]^2.
\end{equation*}
For the Gaussian mixture, each generated point is assigned to its nearest component mean. If $\widehat{\pi}_k$ is the assignment frequency, the mode-mass error is $\mathrm{TV}_{\mathrm{mode}}=\frac12\sum_{k=1}^{9}|\widehat{\pi}_k-\pi_k|$.

\subsection{Image Generation}
\label{app:image-details}

\subsubsection{Data and DLSM Training}

CIFAR-10 uses the standard training set~\citep{krizhevsky2009cifar}. CIFAR-10-LT retains $\operatorname{round}(5000\cdot100^{-c/9})$ images from class $c\in\{0,\ldots,9\}$, using seed $0$ for within-class subsampling. The resulting dataset contains $12{,}408$ images and has a largest-to-smallest class-size ratio of $100$. NCSN++ models use RGB pixel values in $[0,1]$.

CelebA-64 uses the aligned CelebA images~\citep{liu2015faceattributes} with the preprocessing of the released DDIM CelebA model~\citep{song2021ddim}: a $128\times128$ crop with upper-left pixel $(25,57)$ followed by bicubic resizing to $64\times64$. The score model uses pixels in $[-1,1]$. Generated outputs are converted to clipped, rounded, 8-bit RGB images before evaluation.

For CIFAR-10 and CIFAR-10-LT, we use the discrete-VE NCSN++ architecture of~\citet{song2021score} with $62.7$M parameters. For CelebA-64, we use the $64\times64$ U-Net architecture of~\citet{song2021ddim} with base width $64$, channel multipliers $(1,2,2,4)$, two residual blocks per resolution, attention at resolution $16$, and $17.2$M parameters.

All image models use Gaussian perturbations $X_\sigma=X_0+\sigma\varepsilon$, with $\varepsilon\sim\mathcal{N}(0,I_d)$. For the compound-Poisson corrector, the Gaussian jump amplitudes satisfy $\rho_\sigma=\mathcal{N}(0,v_\sigma I_d)$ with $v_\sigma=a_0^2\sigma^2/d$, $a_0=8$, and intensity $\lambda_\sigma=2/v_\sigma$. For CIFAR-10 and CIFAR-10-LT, the noise index is sampled uniformly from the $1000$-level geometric grid between $\sigma_{\max}=50$ and $\sigma_{\min}=0.01$; for CelebA-64, $\log\sigma$ is sampled uniformly over $[\log0.005,\log50]$.

\subsubsection{Sampling and Baselines}

Image baselines include SMLD and NCSN++~\citep{song2019generative,song2021score}, DDPM~\citep{ho2020ddpm}, LIM~\citep{yoon2023lim}, and DLPM~\citep{shariatian2025dlpm}. DDPM uses ancestral sampling, LIM uses its stochastic SDE-A sampler \citep{popov2025improved} with clipping parameter $20$, and DLPM uses stable index $\alpha=1.8$. On CIFAR-10-LT, the retained checkpoints are DDPM at $150{,}000$ updates, DLPM at epoch $500$, and LIM at epoch $700$. The CelebA-64 LIM and DLPM models are trained on the same preprocessed images for $100{,}000$ updates with batch size $128$.

Image sampling selects uniformly spaced indices from the $1000$-level geometric grid between $50$ and $0.01$. We use one LLC update at each selected level, so the number of selected levels equals the LLC NFE. With $a_0=8$ and $h=2(\eta\sigma)^2$, the image update is
\begin{equation*}
X^+=X+\mathcal{T}_{\sqrt{2hd}}\!\left(h\widehat{s}_{\nu_\sigma}(X,\sigma)\right)+\sqrt{Nv_\sigma}\,Z,
\qquad
N\sim\operatorname{Poisson}(2h/v_\sigma),
\qquad
Z\sim\mathcal{N}(0,I_d),
\end{equation*}
where $\mathcal{T}_R(z)=z/(1+\|z\|/R)$.
For CIFAR-10 and CIFAR-10-LT, we additionally apply a final denoising step based on Tweedie's formula~\citep{efron2011tweedie,song2021score}: $X\gets X+\sigma_{\min}^2\widehat{s}_{\mathrm B}(X,\sigma_{\min})$.

Image sampler settings are selected by validation FID, computed from $2048$ generated samples with seed $0$; CIFAR-10-LT uses the long-tailed training reference. Table~\ref{tab:app-image-settings} gives the GLSM step-size parameters at the main reporting budgets.

\begin{table}[!htbp]
\centering
\small
\setlength{\tabcolsep}{4pt}
\caption{GLSM image sampling settings. Each entry reports NFE/$\eta$.}
\label{tab:app-image-settings}
\begin{tabular}{@{}lrrrr@{}}
\toprule
Dataset & \multicolumn{4}{c}{NFE / $\eta$} \\
\midrule
CIFAR-10 & 32/0.2263 & 64/0.16 & 128/0.32 & 256/0.2263 \\
CIFAR-10-LT & 32/0.48 & 64/0.16 & 128/0.32 & 256/0.2263 \\
CelebA-64 & 32/0.2263 & 64/0.32 & 128/0.16 & 256/0.1131 \\
\bottomrule
\end{tabular}
\end{table}

Image SMLD applies $X^+=X+h\widehat{s}_{\mathrm B}(X,\sigma)+\sqrt{2h}Z$ with $h=2(\eta\sigma)^2$. NCSN++ is implemented by predictor-corrector (PC) sampler, which alternates Langevin corrector updates with a reverse-diffusion predictor~\citep{song2021score}; its corrector step size is selected through the sampler signal-to-noise ratio. Each baseline is tuned within its native parameterization.

\paragraph{Truncated $\alpha$-stable jumps on images.}
We also consider an isotropic truncated $\alpha$-stable-type L\'evy measure through its subordinated-Brownian representation. Writing $\beta=\alpha/2$, the subordinator L\'evy measure is proportional to $w^{-1-\beta}\mathbf{1}_{\{0<w<w_{\max}\}}\dd w$, where $w_{\max}=a_0^2\sigma^2/d$ and $a_0=8$. Its intensity is normalized so that the resulting jump covariance per unit time is $2I_d$, matching the Gaussian compound-Poisson setting. The subordinator increments are simulated by sampling jumps above a small cutoff and approximating the remaining small-jump contribution by its first two moments.
\label{app:stable-image}

\subsubsection{Image Evaluation}

We compute FID~\citep{heusel2017fid} from $2048$-dimensional Inception pool features using Clean-FID in \texttt{legacy\_tensorflow} mode~\citep{parmar2022aliased}. For empirical feature means $\mu_{\mathrm G},\mu_{\mathrm R}$ and covariance matrices $C_{\mathrm G},C_{\mathrm R}$,
\begin{equation*}
\mathrm{FID}=\|\mu_{\mathrm G}-\mu_{\mathrm R}\|^2+\operatorname{tr}\!\left(C_{\mathrm G}+C_{\mathrm R}-2(C_{\mathrm R}^{1/2}C_{\mathrm G}C_{\mathrm R}^{1/2})^{1/2}\right).
\end{equation*}
The feature pipeline includes bilinear resizing to $299\times299$.
We use two FID evaluation protocols. For the primary image generation results, we generate $10{,}000$ samples per run and compute FID against the training references: $50{,}000$ CIFAR-10 images, $12{,}408$ CIFAR-10-LT images, or $197{,}599$ preprocessed CelebA-64 images. For hyperparameter selection and the supplementary sampling-schedule experiments, we instead compute validation FID using $2{,}048$ generated samples with seed $0$.

\begin{table}[!htbp]
\centering
\footnotesize
\setlength{\tabcolsep}{4pt}
\caption{Image-generation results with alternative L\'evy measures at 128 NFEs.}
\label{tab:app-stable-image}
\begin{tabular}{@{}lccc@{}}
\toprule
Method & CIFAR-10 FID $\downarrow$ & CIFAR-10-LT FID$_{\mathrm{LT}}\downarrow$ & LT class-TV $\downarrow$ \\
\midrule
NCSN++ PC & $59.5\pm0.8$ & $50.7\pm0.8$ & 0.307 \\
GLSM-CP & $\mathbf{10.07\pm0.33}$ & $10.13\pm0.13$ & \textbf{0.135} \\
GLSM-$\alpha$ (trunc., $\alpha=1.5$) & $15.66\pm0.27$ & $12.36\pm0.29$ & 0.157 \\
GLSM-$\alpha$ (trunc., $\alpha=1.0$) & $11.20\pm0.24$ & $\mathbf{9.50\pm0.13}$ & 0.141 \\
\bottomrule
\end{tabular}
\end{table}

\subsection{Comparison with deterministic probability-flow solvers.}
We evaluate deterministic solvers on the same NCSN++ checkpoint as additional baselines. The DDIM~\citep{song2021ddim} ($\eta=0$) row uses the Euler probability-flow discretization for the VE process; Heun~\citep{karras2022edm} and DPM-Solver++~\citep{lu2022dpmsolverplusplus} use second-order integration. We summarize the results in Table~\ref{tab:app-solver-comparison}.

\begin{table}[!htbp]
\centering
\small
\setlength{\tabcolsep}{5pt}
\caption{CIFAR-10 FID with the same NCSN++ checkpoint for different solvers.}
\label{tab:app-solver-comparison}
\begin{tabular}{@{}lcccc@{}}
\toprule
Sampler & 32 NFE & 64 NFE & 128 NFE & 256 NFE \\
\midrule
DDIM / Euler PF-ODE & 10.34 & 8.83 & 8.29 & 8.11 \\
DPM-Solver++ (2M) & 8.29 & 8.04 & 7.96 & 7.97 \\
Heun PF-ODE & \textbf{8.14} & \textbf{7.97} & \textbf{7.93} & 7.94 \\
GLSM (ours) & 81.8 & 34.1 & 10.07 & \textbf{6.47} \\
\bottomrule
\end{tabular}
\end{table}

These advanced deterministic solvers are preferable at 32--128 evaluations on this pretrained checkpoint, whereas the annealed L\'evy corrector has lower FID at more evaluations. We leave the integration of L\'evy score and deterministic or high-order solvers as future work.

\subsection{Robustness to the Annealing Schedule}
\label{app:schedule-robustness}

We examine how generation quality changes with the number of intermediate noise levels, the updates performed at each level, and the terminal noise scale. The image experiments use compound-Poisson jumps with scale $a_0=8$. We use $L$ sampling stages and $M$ updates per stage in the sampling process.

\subsubsection{Coarse noise ladders}
\label{app:coarse-ladder}

We first fix $(\sigma_{\max},\sigma_{\min})=(50,0.01)$ and use one update per stage, the results are summarized in Table~\ref{tab:app-coarse-ladder}.

\begin{table}[!htbp]
\centering
\small
\caption{CIFAR-10 validation FID with one update per stage and fixed noise endpoints.}
\label{tab:app-coarse-ladder}
\begin{tabular}{@{}rcc@{}}
\toprule
Stages $L$ & SMLD & GLSM (ours) \\
\midrule
 32 & 323.8 & 92.7 \\
 64 & 312.6 & 45.9 \\
128 & 269.3 & 22.3 \\
256 & 202.9 & 18.6 \\
512 & 117.6 & 17.4 \\
1024 & 66.7 & 17.0 \\
\bottomrule
\end{tabular}
\end{table}

GLSM reaches validation FID below $70$ with $64$ distinct noise levels, while SMLD first reaches this threshold at $1024$ stages. Thus GLSM uses approximately $16$ times fewer distinct levels at this threshold on the tested grid.

\subsubsection{Within-level updates and local relaxation}
\label{app:relaxation-depth}

To examine within-level relaxation, we fix the number of noise levels at $L=16$ or $32$ and vary the number of updates $M$ per level. Table~\ref{tab:app-within-level} summarizes the results.

\begin{table}[!htbp]
\centering
\footnotesize
\setlength{\tabcolsep}{3.5pt}
\caption{Validation FID when varying within-level updates $M$ on fixed noise ladders.}
\label{tab:app-within-level}
\begin{subtable}[t]{0.32\linewidth}
\centering
\caption{CIFAR-10 ($L=32$)}
\begin{tabular}{@{}rcc@{}}
\toprule
$M$ & SMLD & GLSM \\
\midrule
1 & 323.8 & 92.7 \\
2 & 312.0 & 134.0 \\
4 & 298.2 & 74.3 \\
8 & 229.5 & 35.6 \\
16 & 153.5 & 25.1 \\
32 & 97.1 & \textbf{20.6} \\
\bottomrule
\end{tabular}
\end{subtable}\hfill
\begin{subtable}[t]{0.65\linewidth}
\centering
\caption{$L=16$}
\begin{tabular}{@{}rcccc@{}}
\toprule
& \multicolumn{2}{c}{CIFAR-10} & \multicolumn{2}{c}{CIFAR-10-LT} \\
\cmidrule(lr){2-3}\cmidrule(l){4-5}
$M$ & SMLD & GLSM & SMLD & GLSM \\
\midrule
8 & 294.0 & 132.6 & 305.9 & 107.0 \\
16 & 256.5 & 93.9 & 268.0 & 71.8 \\
32 & 198.8 & 46.0 & 192.2 & 29.4 \\
64 & 137.9 & 36.0 & 120.8 & 27.2 \\
128 & 89.9 & \textbf{23.9} & 71.4 & \textbf{19.8} \\
\bottomrule
\end{tabular}
\end{subtable}
\end{table}

With $L=32$, GLSM reaches validation FID $20.6$ at $M=32$, compared with $97.1$ for SMLD, although its performance is non-monotone for small $M$. On the coarser $L=16$ ladder, increasing $M$ from $8$ to $128$ reduces GLSM's FID from $132.6$ to $23.9$ on CIFAR-10 and from $107.0$ to $19.8$ on CIFAR-10-LT, outperforming SMLD at each reported $M$. Additional within-level updates therefore improve sampling on coarse noise ladders, while the fixed-budget comparisons below examine how best to allocate those updates.

\subsubsection{Fixed-budget allocation across noise levels}
\label{app:fixed-budget-levels}

\begin{figure}[!htbp]
    \centering
    \includegraphics[width=0.95\linewidth]{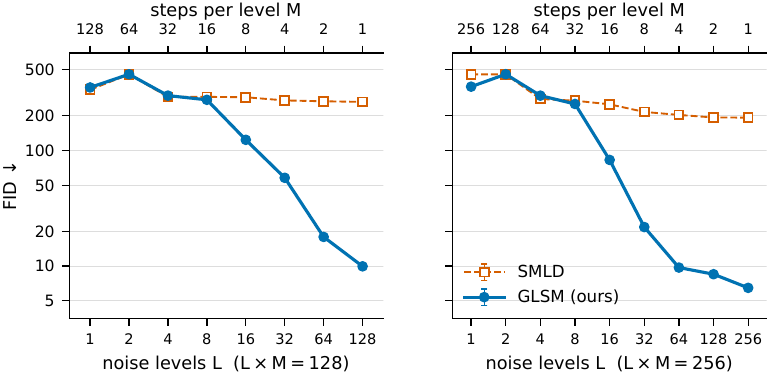}
    \caption{Fixed-budget allocation on CIFAR-10.}
    \label{fig:fid-vs-levels}
\end{figure}

\begin{figure}[!htbp]
    \centering
    \includegraphics[width=0.95\linewidth]{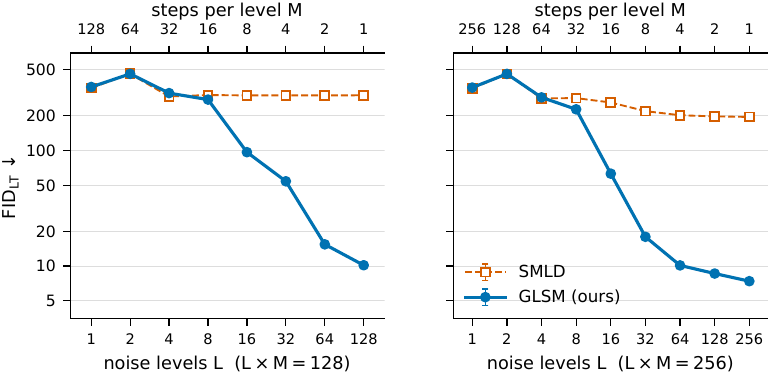}
    \caption{Fixed-budget allocation on CIFAR-10-LT.}
    \label{fig:fid-vs-levels-lt}
\end{figure}

The preceding experiments vary either the number of noise levels or the number of updates per level while leaving the other quantity fixed. We further compare the two allocations at a matched sampling budget. Specifically, we fix the product $L M$ and vary the split between the number of distinct noise levels $L$ and the number of updates $M$ performed at each level. Figure~\ref{fig:fid-vs-levels} reports the resulting FID on CIFAR-10, while Figure~\ref{fig:fid-vs-levels-lt} reports the corresponding FID against the long-tailed reference on CIFAR-10-LT.

Across both datasets and both budgets, GLSM reaches useful FID values with substantially fewer distinct noise levels than SMLD. For example, with 128 NFEs, GLSM reaches FID $58.1$ on CIFAR-10 and $54.2$ on CIFAR-10-LT using only $L=32$ levels and $M=4$ updates per level, whereas SMLD remains at FID $271.9$ and $300.4$, respectively. With $LM=256$, the corresponding $(L,M)=(32,8)$ configurations obtain FID $21.8$ and $17.9$ for GLSM, compared with $216.2$ and $219.6$ for SMLD. The comparison also shows that, at fixed total update budget, both samplers benefit from allocating more computation to distinct noise levels rather than repeatedly updating at a small number of levels. Thus the relevant conclusion is not that GLSM prefers coarse ladders, but that it remains effective under substantially coarser discretizations of the annealing path.

\subsubsection{Terminal noise and the forward horizon}
\label{app:horizon}

We vary $\sigma_{\max}$ while keeping $\sigma_{\min}=0.01$. Under a fixed increasing noise schedule, $\sigma_{\max}=\sigma(T)$, so a larger terminal scale corresponds to a longer forward noising horizon. For each terminal scale and backbone-evaluation budget $C$, we select the number of stages, updates per stage, and step-size parameter using validation FID.

\begin{table}[!htbp]
\centering
\small
\setlength{\tabcolsep}{4pt}
\caption{CIFAR-10 terminal-noise diagnostics.}
\label{tab:app-horizon}
\begin{tabular}{@{}llrrrr@{}}
\toprule
& & \multicolumn{4}{c}{$\sigma_{\max}$} \\
\cmidrule(l){3-6} Method & NFE & 6.19 & 12.46 & 24.85 & 50.00 \\
\midrule
SMLD & 128 & 254.3 & 253.1 & 297.6 & 269.3 \\
SMLD & 256 & 166.4 & 183.3 & 197.7 & 202.9 \\
SMLD & 512 & 94.6 & 100.4 & 109.5 & 117.6 \\
\midrule
NCSN++ & 128 & 60.5 & 54.8 & 61.5 & 71.4 \\
NCSN++ & 256 & 30.7 & 23.9 & 23.8 & 24.8 \\
NCSN++ & 512 & 22.4 & 18.3 & 18.3 & 18.3 \\
\midrule
GLSM (ours) & 128 & 25.9 & 21.5 & 21.9 & 22.3 \\
GLSM (ours) & 256 & 22.7 & 18.8 & 18.6 & 18.6 \\
GLSM (ours) & 512 & 18.0 & 17.5 & 17.7 & 17.4 \\
\bottomrule
\end{tabular}
\end{table}

The prior diagnostic becomes less discriminative as $\sigma_{\max}$ increases, consistent with reduced terminal mismatch. For terminal scales $12.46$, $24.85$, and $50$, GLSM's validation FID ranges across the rounded entries are $0.8$, $0.2$, and $0.3$ at NFEs $128$, $256$, and $512$, respectively. SMLD benefits from a shorter horizon at NFEs $256$ and $512$. NCSN++ also benefits at NFE $128$, while becoming comparatively insensitive to terminal noise at the larger budgets. Thus the horizon sensitivity depends on both the sampler and the computational budget.

\paragraph{Truncated Cauchy.}
We also examine the truncated Cauchy target from Appendix~\ref{app:controlled}. Table~\ref{tab:app-cauchy-horizon} compares methods at $128$ sampler updates and gives their evaluation counts separately. The jump scale is selected by validation from $a_0\in\{4,6,8\}$ for each terminal scale and then held fixed across sampling budgets.

\begin{table}[!htbp]
\centering
\small
\caption{Truncated Cauchy sliced $W_1$ after 128 NFEs.}
\label{tab:app-cauchy-horizon}
\begin{tabular}{@{}rrrr@{}}
\toprule
$\sigma_{\max}$ & Selected $a_0$ & SMLD & GLSM (ours) \\
\midrule
0.1 & 6 & $0.1230\pm0.0036$ & $0.0544\pm0.0042$ \\
0.2 & 8 & $0.2970\pm0.0075$ & $0.0502\pm0.0034$ \\
0.3 & 8 & $0.3170\pm0.0084$ & $0.0527\pm0.0041$ \\
0.5 & 8 & $0.3440\pm0.0087$ & $0.0551\pm0.0036$ \\
1.5 & 8 & $0.3960\pm0.0079$ & $0.0614\pm0.0042$ \\
\bottomrule
\end{tabular}
\end{table}

GLSM is less sensitive to terminal noise in this sweep: its mean sliced $W_1$ ranges from $0.0502$ to $0.0614$, while SMLD's increases from $0.1230$ to $0.3960$. This behavior is estimator dependent. A longer horizon can therefore improve a Brownian baseline and reduce the relative advantage of GLSM.

\subsection{Additional CIFAR-10-LT Results}
\label{app:cifar-lt}

The supplementary CIFAR-10-LT results expand the two quantities reported in Section~\ref{sec:lt-experiments}: support coverage and generation quality within individual classes.

\subsubsection{Evaluation Protocol}

We use feature-space recall~\citep{kynkaanniemi2019improved} and coverage~\citep{naeem2020reliable} with $k=5$. Let $\mathcal{R}$ denote the Inception features of all $12{,}408$ real CIFAR-10-LT images, $\mathcal{G}$ the $10{,}000$ generated features from one seed, and $\mathcal{R}_c\subset\mathcal{R}$ the real images with true label $c$. Write $r_k(z;\mathcal{S})$ for the distance from $z\in\mathcal{S}$ to its $k$th nearest other point in $\mathcal{S}$. We compute
\begin{align*}
\mathrm{Recall}_c&=\frac{1}{|\mathcal{R}_c|}\sum_{x\in\mathcal{R}_c}\mathbf{1}\!\left\{\exists y\in\mathcal{G}:\|x-y\|\le r_k(y;\mathcal{G})\right\},\\
\mathrm{Coverage}_c&=\frac{1}{|\mathcal{R}_c|}\sum_{x\in\mathcal{R}_c}\mathbf{1}\!\left\{\min_{y\in\mathcal{G}}\|x-y\|\le r_k(x;\mathcal{R})\right\}.
\end{align*}
Overall values weight the class-wise quantities by the class frequencies of the long-tailed reference. Tail-3 values are unweighted averages over horse, ship, and truck. Reported values are averaged over three generation seeds.

For class-wise FID, let $\mathcal{G}_{m,c}$ contain samples from method $m$ assigned to class $c$ by the frozen classifier, pooled across the three generation seeds, and let $\mathcal{R}^{\mathrm{bal}}_c$ contain the $5000$ balanced CIFAR-10 training images with true label $c$. We equalize generated sample counts through
\begin{equation*}
n_c=\min\!\left\{1000,\min_{m\in\mathcal{M}}|\mathcal{G}_{m,c}|\right\},
\qquad
\mathcal{M}=\{\text{GLSM},\text{NCSN++},\text{DDPM},\text{DLPM},\text{LIM}\}.
\end{equation*}
For each method and class, we draw $n_c$ generated samples without replacement and compute FID against $\mathcal{R}^{\mathrm{bal}}_c$, averaging over five draws. Applying the same procedure to $n_c$ held-out real images gives a class-specific real-versus-real reference $\mathrm{FID}^{\mathrm{floor}}_c$. We report
\begin{equation*}
\widetilde{\mathrm{FID}}_{m,c}
=\frac15\sum_{r=1}^{5}\mathrm{FID}\!\left(\mathcal{G}^{(r,n_c)}_{m,c},\mathcal{R}^{\mathrm{bal}}_c\right)
-\mathrm{FID}^{\mathrm{floor}}_c.
\end{equation*}
Generated sample counts are matched across methods within each class, and the same real-versus-real reference is subtracted from every method in that class.

Figure~\ref{fig:lt-tsne} uses the matched $128$-NFE sample pools. We jointly embed Inception features of the real CIFAR-10-LT reference and generated samples, reduce the combined features to $50$ dimensions by PCA, and apply two-dimensional Barnes--Hut t-SNE with perplexity $30$, PCA initialization, random seed $0$, and $1000$ iterations~\citep{vanDerMaaten2008tsne,vanDerMaaten2014accelerating}.

\subsubsection{Additional Support-Coverage Comparisons}

The broader low-NFE comparison uses DDIM, DPM-Solver, and DPM-Solver++ with the DDPM checkpoint retained at $150{,}000$ updates, and LIM-SDE-E with the LIM checkpoint retained at epoch $700$. DDIM uses $\eta=0$ on a quadratic time grid. DPM-Solver and DPM-Solver++ use multistep order $3$ at the reported budget; DPM-Solver uses a log-SNR grid with a final denoising evaluation, while DPM-Solver++ uses a uniform-time grid without an additional denoising evaluation~\citep{lu2022dpmsolver,lu2022dpmsolverplusplus}. LIM-SDE-E follows the exact-marginal-form update of~\citet{popov2025improved} with $\eta_t=t^{1/5}$ on the published time grid.

\begin{table}[!htbp]
\centering
\small
\setlength{\tabcolsep}{8pt}
\caption{CIFAR-10-LT coverage at low NFE budgets.}
\label{tab:app-fast-lt}
\begin{tabular}{@{}lrr@{}}
\toprule
Method & NFE & Coverage $\uparrow$ \\
\midrule
GLSM (ours) & 128 & \textbf{0.868} \\
DDIM~\citep{song2021ddim} & 100 & 0.835 \\
DPM-Solver~\citep{lu2022dpmsolver} & 100 & 0.826 \\
DPM-Solver++~\citep{lu2022dpmsolverplusplus} & 100 & 0.809 \\
LIM-SDE-E~\citep{popov2025improved} & 100 & 0.787 \\
\bottomrule
\end{tabular}
\end{table}

Table~\ref{tab:app-lt-128} expands the matched comparison in the main text to include both overall and Tail-3 recall and coverage.

\begin{table}[!htbp]
\centering
\small
\setlength{\tabcolsep}{5pt}
\caption{CIFAR-10-LT support recovery near $128$ NFEs. Tail-3 averages horse, ship, and truck.}
\label{tab:app-lt-128}
\begin{tabular}{@{}lrrrr@{}}
\toprule
Method & Recall $\uparrow$ & Coverage $\uparrow$ & Tail-3 Recall $\uparrow$ & Tail-3 Coverage $\uparrow$ \\
\midrule
GLSM (ours)  & \textbf{0.687} & \textbf{0.868} & \textbf{0.758} & \textbf{0.967} \\
SMLD & 0.000 & 0.007 & 0.000 & 0.001 \\
NCSN++   & 0.596 & 0.552 & 0.677 & 0.845 \\
DDPM & 0.372 & 0.321 & 0.442 & 0.293 \\
DLPM & 0.603 & 0.779 & 0.617 & 0.629 \\
LIM  & 0.602 & 0.659 & 0.619 & 0.549 \\
\bottomrule
\end{tabular}
\end{table}

At the larger budget, the same coverage pattern persists (Table~\ref{tab:app-lt-256}).

\begin{table}[!htbp]
\centering
\small
\caption{CIFAR-10-LT coverage near $256$ NFEs. Tail-3 averages horse, ship, and truck.}
\label{tab:app-lt-256}
\begin{tabular}{@{}lrr@{}}
\toprule
Method & Coverage $\uparrow$ & Tail-3 Coverage $\uparrow$ \\
\midrule
GLSM (ours)  & \textbf{0.905} & \textbf{0.977} \\
NCSN++   & 0.858 & 0.970 \\
DLPM & 0.787 & 0.636 \\
LIM  & 0.745 & 0.637 \\
DDPM & 0.695 & 0.613 \\
\bottomrule
\end{tabular}
\end{table}

\clearpage
\subsubsection{Class-Conditional Quality}

After equalizing generated class counts, GLSM gives the lowest class-wise FID in all ten classes. Table~\ref{tab:app-cifar-lt-classfid} reports the complete class-wise comparison.

\begin{table}[!htbp]
    \centering
    \small
    \setlength{\tabcolsep}{3.2pt}
    \caption{Class-wise FID on CIFAR-10-LT near $128$ NFEs. Lower is better.}
    \label{tab:app-cifar-lt-classfid}
    \begin{tabular}{@{}lrrrrrrrrrrr@{}}
        \toprule
        & Plane & Car & Bird & Cat & Deer & Dog & Frog & Horse & Ship & Truck & Mean \\
        \midrule
        GLSM (ours) & \textbf{4.6} & \textbf{3.1} & \textbf{7.8} & \textbf{9.4} & \textbf{5.6} & \textbf{25.3} & \textbf{9.8} & \textbf{12.2} & \textbf{13.8} & \textbf{16.1} & \textbf{10.8} \\
        DLPM & 9.7 & 4.3 & 26.0 & 29.9 & 30.1 & 57.0 & 74.8 & 69.3 & 51.3 & 133.1 & 48.5 \\
        LIM  & 24.7 & 13.2 & 31.1 & 37.2 & 30.1 & 57.9 & 43.6 & 76.0 & 65.2 & 67.3 & 44.6 \\
        NCSN++   & 49.7 & 26.4 & 80.7 & 61.2 & 42.0 & 72.5 & 78.8 & 53.8 & 57.8 & 71.0 & 59.4 \\
        DDPM & 63.9 & 47.9 & 51.5 & 65.2 & 50.1 & 73.4 & 63.7 & 75.3 & 88.7 & 113.9 & 69.3 \\
        \bottomrule
    \end{tabular}
\end{table}

The equal-count analysis also gives the highest mean class-wise recall for GLSM.

\begin{table}[!htbp]
\centering
\footnotesize
\setlength{\tabcolsep}{3.1pt}
\caption{Per-class recall near $128$ NFEs after equalizing generated class counts across methods. The final column is the unweighted class mean.}
\label{tab:app-lt-recall}
\begin{tabular}{@{}lrrrrrrrrrrr@{}}
\toprule
Method & Plane & Car & Bird & Cat & Deer & Dog & Frog & Horse & Ship & Truck & Mean \\
\midrule
GLSM (ours) & 0.708 & 0.652 & 0.695 & 0.680 & 0.722 & 0.781 & 0.714 & 0.781 & 0.743 & 0.761 & \textbf{0.724} \\
NCSN++ & 0.629 & 0.614 & 0.637 & 0.556 & 0.658 & 0.730 & 0.639 & 0.782 & 0.644 & 0.716 & 0.661 \\
DDPM & 0.379 & 0.406 & 0.513 & 0.364 & 0.575 & 0.475 & 0.511 & 0.606 & 0.556 & 0.621 & 0.501 \\
DLPM & 0.645 & 0.580 & 0.671 & 0.552 & 0.717 & 0.609 & 0.591 & 0.815 & 0.651 & 0.808 & 0.664 \\
LIM & 0.617 & 0.581 & 0.699 & 0.555 & 0.735 & 0.659 & 0.642 & 0.834 & 0.717 & 0.793 & 0.683 \\
\bottomrule
\end{tabular}
\end{table}

\FloatBarrier

\subsection{Additional Generated Samples}
\label{app:generated-samples}
\setlength{\intextsep}{6pt}
\captionsetup[figure]{skip=6pt}

\subsubsection{Unconditional samples at matched sampling budgets}

\begin{figure}[H]
    \centering
    \includegraphics[width=0.92\linewidth]{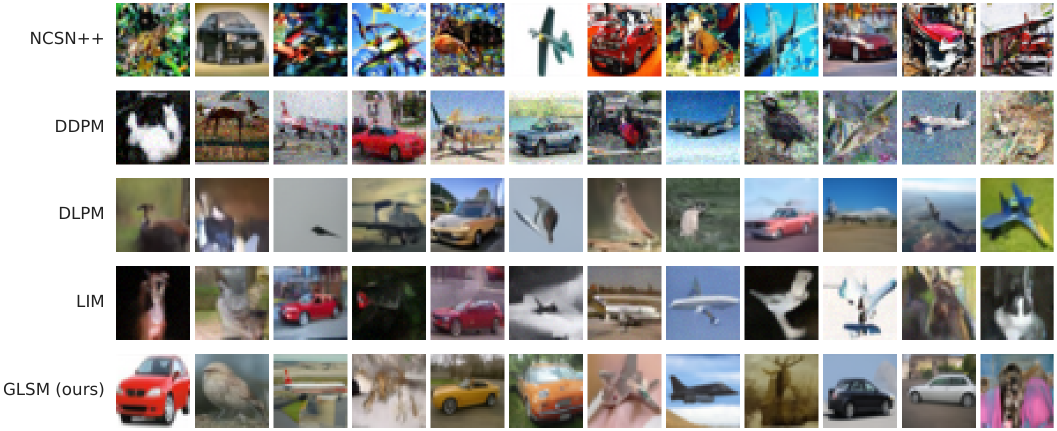}
    \caption{Unconditional CIFAR-10-LT samples at near $128$ NFEs.}
    \label{fig:app-lt-uncond}
\end{figure}

Figure~\ref{fig:app-lt-uncond} shows unconditional CIFAR-10-LT samples at approximately $128$ NFEs. For each method, we display the first twelve samples from the stored seed-$1$ generation pool, without class-based or visual selection.

\begin{figure}[H]
    \centering
    \includegraphics[width=0.92\linewidth]{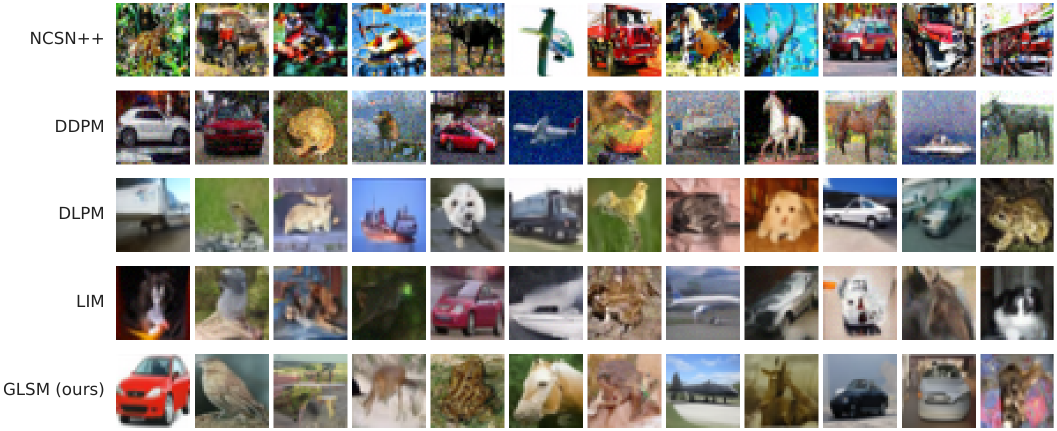}
    \caption{Unconditional CIFAR-10 samples at near $128$ NFEs.}
    \label{fig:app-cifar10-uncond}
\end{figure}

\clearpage
Figure~\ref{fig:app-cifar10-uncond} gives the corresponding comparison on balanced CIFAR-10.

\subsubsection{Rare-class samples on CIFAR-10-LT}

\begin{figure}[H]
    \centering
    \includegraphics[width=0.92\linewidth]{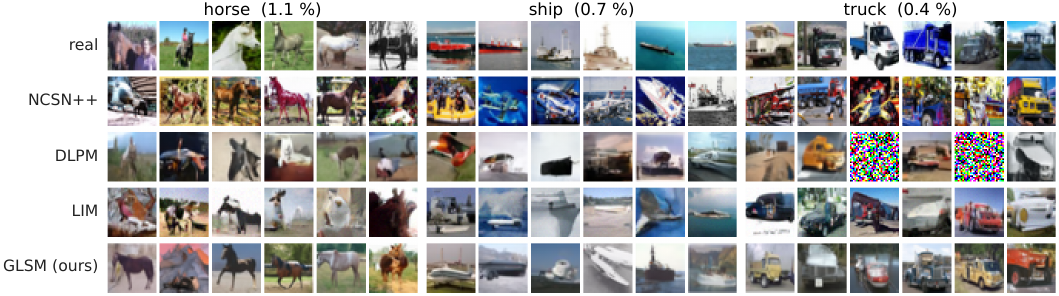}
    \caption{Generation of rare CIFAR-10-LT classes at near $128$ NFEs.}
    \label{fig:app-lt-tail-samples}
\end{figure}

\subsubsection{Additional high-budget GLSM samples}

\begin{figure}[H]
    \centering
    \begin{minipage}[t]{0.46\linewidth}
        \centering
        \includegraphics[width=\linewidth]{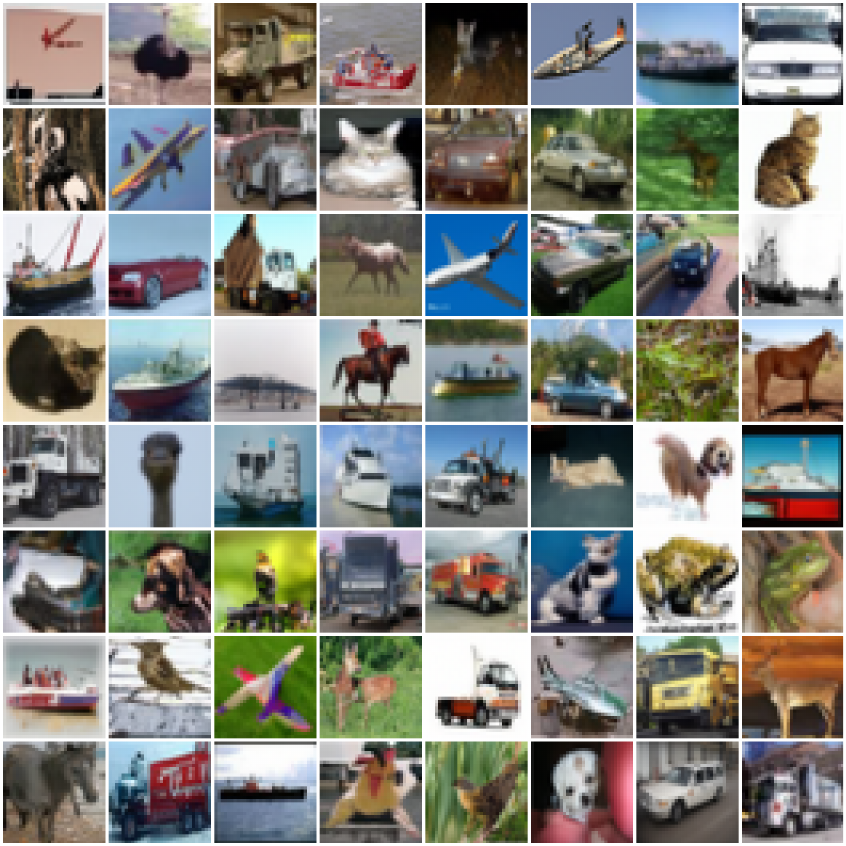}
        \par\smallskip
        {\small (a) CIFAR-10}
    \end{minipage}
    \hspace{0.02\linewidth}
    \begin{minipage}[t]{0.46\linewidth}
        \centering
        \includegraphics[width=\linewidth]{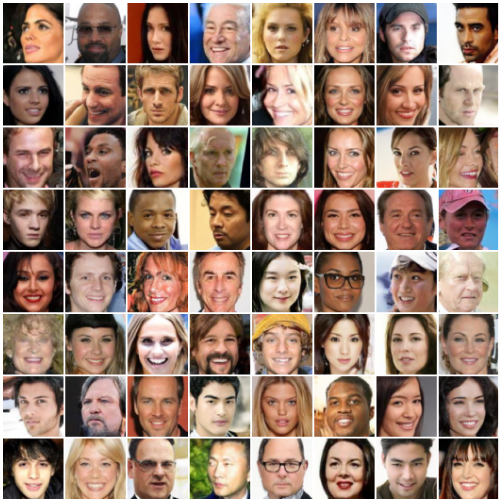}
        \par\smallskip
        {\small (b) CelebA-64}
    \end{minipage}
    \caption{Additional samples generated by GLSM on CIFAR-10 and CelebA-64.}
    \label{fig:additional-samples}
\end{figure}
\end{document}